\documentclass{article}

\usepackage[final]{neurips_2022}

\usepackage[utf8]{inputenc} 
\usepackage[T1]{fontenc}    
\usepackage{hyperref}       
\usepackage{url}            
\usepackage{booktabs}       
\usepackage{amsfonts}       
\usepackage{nicefrac}       
\usepackage{microtype}      
\usepackage{xcolor}         
\usepackage{algorithm}
\usepackage{algpseudocode}
\usepackage{graphicx}
\usepackage{subcaption}
\usepackage{amsmath}

\title{GSAC: Guided Soft Actor Critic using Heterogeneous Demonstrations}

\author{%
  Banafsheh Karimian \\
  M.Sc. Thesis Paper\\
  School of Electrical and Computer Engineering, College of Engineering\\
  University of Tehran\\
}

\begin{document}

\maketitle

\begin{abstract}
Reinforcement learning (RL) has shown considerable success in a wide range of decision-making problems, yet it often suffers from slow learning and sample inefficiency. Learning from demonstrations can alleviate these limitations by incorporating knowledge from other agents into the learning process. However, most existing approaches assume that demonstrations are collected from agents performing the same task as the learning agent, even when their level of expertise varies. Obtaining such demonstrations can be costly, time-consuming, or even infeasible for complex tasks. In contrast, humans can learn from the experiences of others even when their goals differ. Inspired by this ability, we propose Guided Soft Actor-Critic (GSAC), a reinforcement learning method that leverages heterogeneous demonstrator policies without prior knowledge of their expertise or relevance to the target task. GSAC uses off-policy evaluation to identify a suitable guide policy among the available demonstrators and the learning agent itself. Drawing on the free energy framework, we incorporate a KL-divergence regularization term into the Soft Actor-Critic objective to guide learning while preserving the agent's ability to learn independently. We establish theoretical convergence results in the tabular setting and evaluate GSAC on robotic manipulation tasks. Our experimental results show that GSAC can accelerate learning and improve performance using demonstrators trained on different tasks, while remaining effective in the presence of poor demonstrations.
\end{abstract}
\section{Introduction}

Reinforcement learning (RL), inspired by the way humans and animals learn through interaction with their surroundings \cite{collins2019reinforcement}, has shown considerable success in a wide range of sequential decision-making problems, including robotic manipulation \cite{kober2013reinforcement}, game playing \cite{szita2012reinforcement}, and autonomous driving \cite{Sallab_2017}. By interacting with the environment, a reinforcement learning agent aims to learn a policy that maximizes its expected cumulative reward. Despite its success, reinforcement learning still faces several challenges, particularly in complex environments, where learning can be time-consuming, require a large number of interactions with the environment, and depend heavily on the design of the reward function \cite{dulacarnold2019challenges}.

Unlike agents that learn solely through their own experiences, humans and animals also benefit from observing and learning from others. Inspired by this ability, learning from demonstrations has been widely studied as a means of incorporating external knowledge into the reinforcement learning process, reducing unnecessary exploration and improving learning efficiency \cite{borsa2017observational}. However, most existing approaches assume that demonstrations are collected from agents performing the same task as the learning agent, whether optimally or suboptimally. Collecting such demonstrations can be costly, time-consuming, or even infeasible, particularly when the target task is complex \cite{xue2023guarded}.

Humans, however, are not necessarily limited to learning from others who pursue the same goal. For instance, someone learning to pick up and relocate an object may benefit from observing others reaching for or pushing objects, even though none of these behaviors individually accomplish the intended task. This motivates an important question: can a reinforcement learning agent benefit from demonstrations of different tasks without prior knowledge of their relevance or quality?

\begin{figure}[t]
    \centering
    \includegraphics[width=0.5\textwidth]{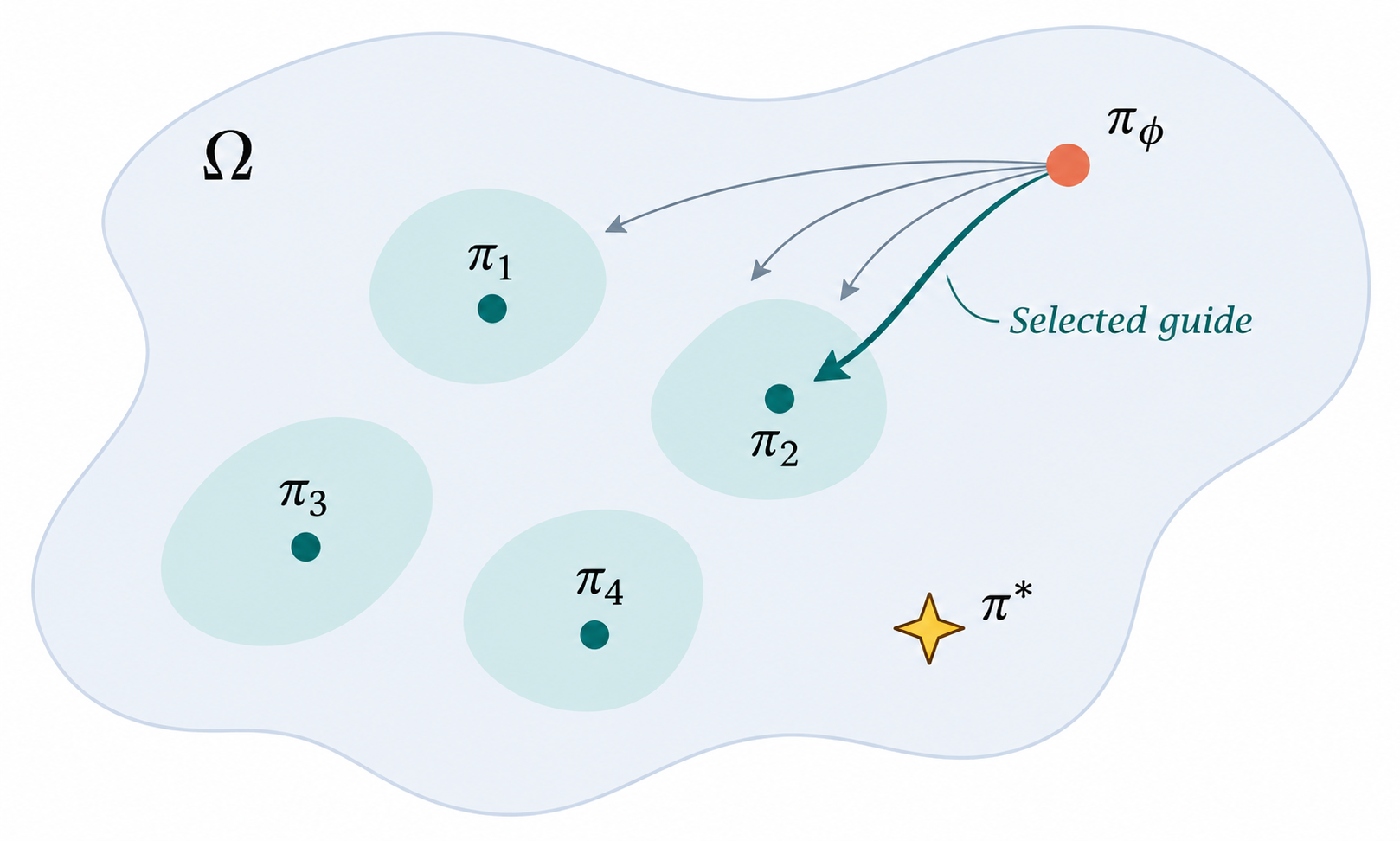}
    \caption{Illustration of guided exploration in the policy space $\Omega$. The learning agent can use heterogeneous demonstrator policies to guide its search toward the optimal policy, without requiring any demonstrator to solve the target task.}
    \label{fig2}
\end{figure}

In this work, we investigate reinforcement learning from heterogeneous demonstrators. We consider a setting in which the learning agent has access to a set of demonstrator policies that operate in a shared state and action space but may pursue different objectives. Rather than directly imitating these policies, we aim to use the knowledge they encode to guide exploration in the policy space. As illustrated in Fig.~\ref{fig2}, each demonstrator policy represents a potential source of guidance that may help the learning agent search for an optimal policy.

To this end, we propose Guided Soft Actor-Critic (GSAC), an extension of the Soft Actor-Critic algorithm that incorporates knowledge from heterogeneous demonstrator policies. Drawing on the information-theoretic free energy framework \cite{Ortega2015InformationTheoreticBR}, GSAC introduces a KL-divergence regularization term into the learning objective to guide the agent toward a selected policy while maximizing its own expected return. The guide policy is dynamically selected through off-policy evaluation using the learning agent's experiences. When no demonstrator is estimated to perform better than the learning agent, the agent continues learning independently using the standard Soft Actor-Critic objective.

The main contributions of this work are summarized as follows:

\begin{itemize}
    \item We investigate reinforcement learning from heterogeneous demonstrators that may pursue different objectives, without assuming prior knowledge of their expertise or relevance to the target task.

    \item We introduce GSAC, a reinforcement learning method that dynamically evaluates demonstrator policies and incorporates useful guidance into the actor and critic objectives through KL-divergence regularization.

    \item We formulate guided soft policy iteration and provide a theoretical analysis of its policy improvement and convergence properties in the tabular setting.

    \item Through experiments on robotic manipulation tasks, we demonstrate the ability of GSAC to improve learning efficiency using heterogeneous demonstrators, benefit from expert demonstrators, and remain effective in the presence of poor demonstrators.
\end{itemize}
\section{Related work}
Demonstrations are used for more than three decades for learning problems, especially in fields such as robotics. At first, remotely controlled robots were used to gather demonstrations \cite{lozano1983robot, dufay1984approach, levas1984user, segre1985explanation}. This remote controlling was hard and needed expertise in robot remote controlling, thus other methods were proposed such as moving robot's body manually or using computer vision \cite{kuniyoshi1991teaching, kuniyoshi1994learning, kang1995robot}.\\
At first demonstrations were used alone to only produce the exact behaviour of the demonstrators, but this in fact had many disadvantages. One of the disadvantages comes from the fact that demonstrations can not cover the whole state space. In addition to that the quality of demonstrations influenced the performance of the agent greatly. The idea to solve these problems was to use other methods such as Reinforcement Learning alongside learning from demonstrations \cite{argall2009survey}.\\ 
A two phased method is used in \cite{smart2002effective} to merge reinforcement learning with learning from demonstrations. At the first phase a teacher selects the appropriate actions and the reinforcement learning module  trained on the selected actions. The second phase selects the actions according to reinforcement learning module and continues to learn. In addition, \cite{taylor2011integrating} records the policies using remotely controlling the agent or applying a sub-optimal policy and extracts some rules from the demonstrations. Then the agent decides online whether to use these rules or use its internal reinforcement learning. \\
Reinforcement learning could also use learning from demonstrations to improve its performance. One of the most important disadvantages of reinforcement learning methods is being sample inefficient and time-consuming. To address such limitations, similar to \cite{taylor2011integrating}, in \cite{rajeswaran2017learning} reinforcement learning is used together with learning from demonstrations, but with the goal of decreasing the learning time of reinforcement learning. The error of imitation learning is added to the error of reinforcement learning in \cite{nair2018overcoming} and when the reinforcement reached the performance of demonstrations this error will no longer be used.\\ 
 States of demonstrations are used in \cite{salimans2018learning} as the starting states and \cite{brys2015reinforcement} biases its decision to demonstrations using shaping reward function. In \cite{abbeel2005exploration} appropriate representations are learned from demonstrations and reinforcement learning is used to continue learning with the learned demonstrations. Other methods such as pre-processing using demonstrations \cite{cruz2017pre} and filling memory with demonstrations \cite{hester2018deep, vecerik2017leveraging} are used to improve the learning pace of reinforcement learning algorithms. \\
Another disadvantage of reinforcement learning is being unable to find optimal policy when the state space is large. In \cite{cobo2011automatic} the states that look irrelevant to the agents goal are extracted from demonstrations to decrease the search space. In addition, sparse reward environments are difficult for reinforcement learning agents to solve, which is addressed in \cite{kang2018policy} by encouraging the agent to explore states similar to observations. \cite{torrey2020reinforcement} also adds causality to reinforcement learning from demonstrations to solve sparse reward problems. \\
In recent methods, there are few ones who address improving reinforcement learning from non optimal demonstration. A method named self imitation learning \cite{oh2018self}, which imitates from its past experiences, is used in \cite{pshikhachev2022self} to imitate demonstrations that can work well for sub optimal demonstrations as well. 
\cite{chen2022anomaly} assumes that all demonstrations are from the same task but with different quality. The method proposed is weight demonstrations, and use them considering their correspondence weights per each state action pair.
\cite{wang2022efficient} creates an ensemble of demonstrations and adds pairs that have high weight to the ensemble.  Finally, \cite{gupta2019relay} breaks demonstrations as sub demonstrations and uses them as new demonstrations. We will compare our method with the latest and state of the art work in using demonstrations, TS2C \cite{xue2023guarded}, in which the proposed method also assumes that the demonstrator, or here the teacher, is performing the same task but it might not be a well-performing teacher. \\
Compared to other methods, our method does not assume the demonstrators being optimal or sub-optimal and even relevant to the purpose of our agent. Not only this, but also we do not only assume to have one demonstrator. We evaluate multiple demonstrators and use the best one, if it is better than our policy. We show that our method is able to successfully use expert and demonstrators that are not directly relevant to our agent's task, and outperform TS2C. 
\section{Problem Formulation}

We consider a learning agent (LA) interacting with an environment modeled as a Markov Decision Process (MDP), defined by the tuple $\langle \mathcal{S}, \mathcal{A}, P, r, \gamma, \mu \rangle$, where $\mathcal{S}$ and $\mathcal{A}$ denote the state and action spaces, respectively, $P$ is the transition probability function, $r: \mathcal{S} \times \mathcal{A} \rightarrow \mathbb{R}$ is the reward function, $\gamma \in (0,1)$ is the discount factor, and $\mu$ is the initial state distribution. Both discrete and continuous state and action spaces are considered.

A policy $\pi(\cdot \mid s)$ defines a probability distribution over actions given a state $s$. Interacting with the environment under policy $\pi$ generates a trajectory $\tau = (s_0, a_0, s_1, a_1, \ldots, s_H)$, where $H$ denotes the episode horizon. We use $\rho_\pi(s_t)$ and $\rho_\pi(s_t,a_t)$ to denote the state and state-action marginals of the trajectory distribution induced by $\pi$, respectively. The objective of standard reinforcement learning is to find an optimal policy $\pi^*$ among the set of possible policies $\Pi$ that maximizes the expected discounted return:
\begin{equation}
    \pi^* = \arg\max_{\pi \in \Pi}
    \mathbb{E}_{\tau \sim \pi}
    \left[\sum_{t=0}^{H-1} \gamma^t r(s_t,a_t)\right].
\end{equation}

In addition to its own experiences, the learning agent has access to knowledge from $k$ other agents, referred to as demonstrators. Unlike conventional learning from demonstrations, we do not require these agents to perform the same task as the learning agent. Each demonstrator may pursue a different objective, characterized by its own reward function $r_i$. Neither the relevance of these objectives nor the level of expertise of the demonstrators with respect to the target task is known to the learning agent.

Each demonstrator $i$ may provide a set of demonstrations $\mathcal{D}_i = \{\tau^i_1, \ldots, \tau^i_{n_i}\}$, where each demonstration consists of a sequence of observed states and actions:
\begin{equation}
    \tau^i_j = (s^i_0, a^i_0, \ldots, s^i_{H_j}).
\end{equation}
While the demonstrators' behavior is observable, their reward functions are unknown to the learning agent. In this work, we assume access to a set of demonstrator policies, which may be obtained from such demonstrations:
\begin{equation}
    \Pi_d = \{\pi_{\phi_1}, \ldots, \pi_{\phi_k}\}.
\end{equation}

We assume that the demonstrators and the learning agent share the same state and action spaces, allowing their policies to be evaluated and used directly within the learning agent's environment. Extending this setting to demonstrators with different state and action spaces is left for future work.

Our objective is to leverage the available demonstrator policies to improve the learning process without restricting the learning agent to their behavior or level of performance. Inspired by the information-theoretic free energy framework, we seek to balance maximizing the expected return with minimizing the information cost of deviating from a suitable guide policy. To this end, we extend Soft Actor-Critic (SAC) by introducing a guidance term into its learning objective, alongside its existing reward maximization and entropy regularization terms.
\section{Preliminaries}

\subsection{Soft Actor-Critic}
\label{SAC}

Soft Actor-Critic (SAC) is an off-policy actor-critic algorithm based on the maximum entropy reinforcement learning framework \cite{haarnoja2018soft}. In addition to maximizing the expected cumulative reward, SAC encourages exploration by maximizing the entropy of the policy. Its objective can be formulated as
\begin{equation}
    J^{\mathrm{SAC}}(\pi) =
    \sum_{t=0}^{H-1} \gamma^t
    \mathbb{E}_{(s_t,a_t)\sim\rho_\pi}
    \left[
        r(s_t,a_t) +
        \alpha \mathcal{H}(\pi(\cdot\mid s_t))
    \right],
    \label{JSAC}
\end{equation}
where $\mathcal{H}$ denotes the entropy of the policy and $\alpha$ is a temperature parameter that controls the trade-off between reward maximization and entropy maximization.

SAC uses a stochastic policy $\pi_\phi$ and an action-value function $Q_\theta$, parameterized by $\phi$ and $\theta$, respectively. The policy is updated by minimizing the KL-divergence between the current policy and a Boltzmann distribution induced by the action-value function:
\begin{equation}
    J_\pi^{\mathrm{SAC}}(\phi) =
    \mathbb{E}_{s_t\sim D}
    \left[
        D_{\mathrm{KL}}\left(
            \pi_\phi(\cdot\mid s_t)
            \,\bigg\|\,
            \frac{\exp(Q_\theta(s_t,\cdot)/\alpha)}
            {Z_\theta(s_t)}
        \right)
    \right],
    \label{JpiSAC}
\end{equation}
where $D$ denotes the experience replay buffer and $Z_\theta(s_t)$ is the partition function that normalizes the distribution.

The critic is updated by minimizing the soft Bellman residual:
\begin{equation}
    J_Q^{\mathrm{SAC}}(\theta) =
    \mathbb{E}_{(s_t,a_t)\sim D}
    \left[
        \frac{1}{2}
        \left(
            Q_\theta(s_t,a_t) -
            \hat{Q}_\theta(s_t,a_t)
        \right)^2
    \right],
    \label{JQSAC}
\end{equation}
where the target action-value function is given by
\begin{equation}
    \hat{Q}_\theta(s_t,a_t) =
    r(s_t,a_t) +
    \gamma \mathbb{E}_{s_{t+1}\sim P(\cdot\mid s_t,a_t)}
    \left[V(s_{t+1})\right],
\end{equation}
and the soft state-value function is defined as
\begin{equation}
    V(s_t) =
    \mathbb{E}_{a_t\sim\pi_\phi(\cdot\mid s_t)}
    \left[
        Q_\theta(s_t,a_t) -
        \alpha\log\pi_\phi(a_t\mid s_t)
    \right].
\end{equation}

Through these updates, SAC learns a policy that balances the expected return with exploration. In the following section, we build on this framework by incorporating guidance from demonstrator policies into both the actor and critic objectives.

\subsection{Free Energy}

The free energy framework provides an information-theoretic approach to bounded-rational decision-making, in which an agent seeks to maximize its expected utility while accounting for the cost of information processing \cite{Ortega2015InformationTheoreticBR}. Rather than optimizing utility alone, the agent considers the cost of deviating from a prior policy that represents its available knowledge.

Given a state $s$, a utility function $U(s,a)$, and a prior policy $\pi_0(a\mid s)$, the optimal policy under this framework is obtained by minimizing the free energy:
\begin{equation}
    \pi^*(\cdot\mid s) =
    \arg\min_{\pi(\cdot\mid s)}
    \mathbb{E}_{a\sim\pi(\cdot\mid s)}
    \left[
        \frac{1}{\beta}
        \log\frac{\pi(a\mid s)}{\pi_0(a\mid s)}
        - U(s,a)
    \right],
\end{equation}
where $\beta > 0$ is an inverse temperature parameter that controls the trade-off between utility maximization and information processing cost. Equivalently, this objective can be expressed as
\begin{equation}
    \pi^*(\cdot\mid s) =
    \arg\max_{\pi(\cdot\mid s)}
    \left[
        \mathbb{E}_{a\sim\pi(\cdot\mid s)}[U(s,a)]
        - \frac{1}{\beta}
        D_{\mathrm{KL}}\left(
            \pi(\cdot\mid s)
            \,\|\, \pi_0(\cdot\mid s)
        \right)
    \right].
\end{equation}

This formulation allows an agent to incorporate prior knowledge into its decision-making process without being restricted to the behavior represented by the prior policy. In our setting, we draw on this idea by using a policy selected from the available demonstrators as a source of prior knowledge to guide the learning agent.
\section{The Proposed Method}

\begin{figure}[t]
    \centering
    \includegraphics[width=\textwidth]{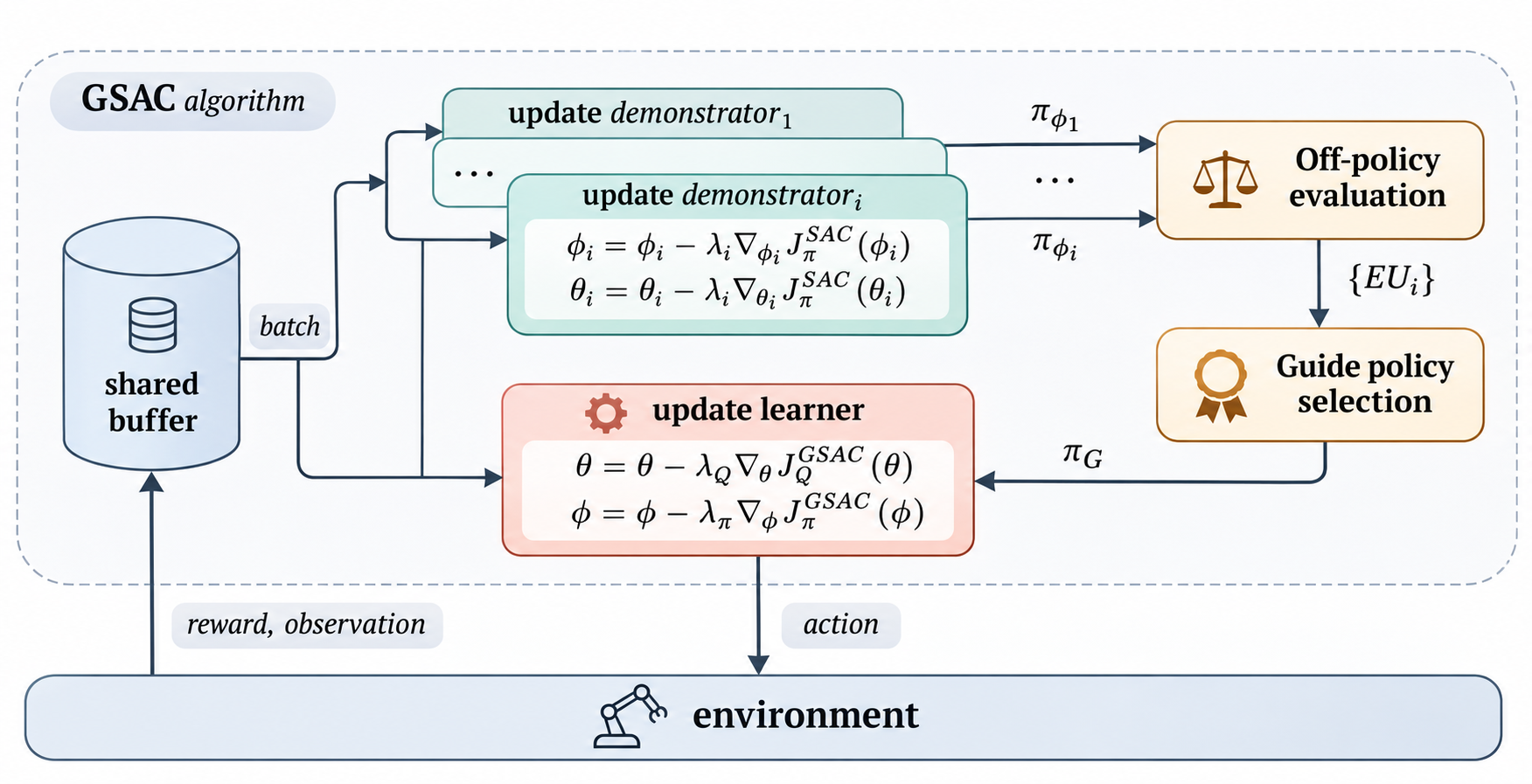}
    \caption{Overview of GSAC. The demonstrator policies and their critics are updated using experiences collected by the learning agent. The updated policies are evaluated to identify a suitable guide policy, which is then used to update the actor and critic of the learning agent.}
    \label{dia}
\end{figure}

As illustrated in Fig.~\ref{fig2}, our goal is to use the knowledge encoded in demonstrator policies to guide the learning agent in its search for an optimal policy. Rather than assuming that all demonstrators provide useful information, we evaluate their policies throughout training and determine whether their guidance can benefit the learning agent.

An overview of the proposed method, Guided Soft Actor-Critic (GSAC), is presented in Fig.~\ref{dia}. In addition to the learning agent's policy $\pi_\phi$, we assume access to a set of $k$ demonstrator policies $\Pi_d = \{\pi_{\phi_1}, \ldots, \pi_{\phi_k}\}$. For each demonstrator, we initialize a corresponding critic, resulting in a set of critics $Q_d = \{Q_{\theta_1}, \ldots, Q_{\theta_k}\}$. Both the demonstrator policies and their critics are updated using the experiences collected by the learning agent and the standard SAC objectives introduced in Sec.~\ref{SAC}. The updated policies are then evaluated using off-policy samples to select a guide policy. This guide policy is incorporated into the actor and critic objectives of the learning agent.

We first introduce guided soft policy iteration in the tabular setting and discuss its theoretical properties. We then extend this formulation to continuous control and describe the individual components of GSAC.

\subsection{Guided Soft Policy Iteration}

Inspired by the free energy framework, we extend the maximum entropy objective of SAC by introducing an additional term that encourages the learning agent to remain close to a guide policy. The resulting objective is defined as
\begin{equation}
    \begin{aligned}
        J^{\mathrm{GSAC}}(\pi)
        = \mathbb{E}_{\tau\sim\pi}
        \Bigg[\sum_{t=0}^{H-1}\gamma^t
        \Big(
            &r(s_t,a_t)
            + \alpha\mathcal{H}(\pi(\cdot\mid s_t)) \\
            &- \lambda D_{\mathrm{KL}}\left(
                \pi(\cdot\mid s_t)
                \| \pi_G(\cdot\mid s_t)
            \right)
        \Big)\Bigg],
    \end{aligned}
    \label{JGSAC}
\end{equation}
where $\pi_G$ denotes the guide policy and $\lambda \geq 0$ controls the strength of its influence. While the first two terms correspond to the standard maximum entropy objective, the additional KL-divergence term encourages the agent to benefit from the knowledge encoded in the guide policy. When $\lambda=0$, the objective reduces to that of standard SAC.

We first consider a finite tabular MDP with bounded rewards, $\gamma\in(0,1)$, $\alpha>0$, and a fixed guide policy with full support. For the theoretical analysis, we consider the infinite-horizon discounted setting. Finite-horizon problems can be treated similarly by including the remaining time in the state and terminating the return at the episode horizon.

\paragraph{Guided soft policy evaluation.}
For a fixed policy $\pi$ and guide policy $\pi_G$, we define the guided soft Bellman operator as
\begin{equation}
    \mathcal{T}^{\pi}_{G}Q(s,a)
    =
    r(s,a)
    + \gamma
    \mathbb{E}_{s'\sim P(\cdot\mid s,a)}
    \left[V_G(\pi,Q;s')\right],
    \label{guided_bellman}
\end{equation}
where
\begin{equation}
    \begin{aligned}
        V_G(\pi,Q;s)
        =
        \mathbb{E}_{a\sim\pi(\cdot\mid s)}
        \Big[
            &Q(s,a)
            - \alpha\log\pi(a\mid s) \\
            &-\lambda\log
            \frac{\pi(a\mid s)}
                 {\pi_G(a\mid s)}
        \Big].
    \end{aligned}
    \label{guided_value}
\end{equation}

Since the entropy and guidance terms are independent of $Q$, for any two action-value functions $Q_1$ and $Q_2$, we have
\begin{equation}
    \left\|
        \mathcal{T}_G^\pi Q_1-
        \mathcal{T}_G^\pi Q_2
    \right\|_\infty
    \leq
    \gamma\|Q_1-Q_2\|_\infty.
\end{equation}
Thus, $\mathcal{T}_G^\pi$ is a contraction, and repeatedly applying this operator to an arbitrary initial action-value function converges to its unique fixed point, denoted by $Q_G^\pi$.

\paragraph{Guided soft policy improvement.}
Following SAC, we improve the policy by minimizing its KL-divergence to the Boltzmann distribution induced by the action-value function. In addition, we minimize its KL-divergence to the guide policy:
\begin{equation}
    \begin{aligned}
        \pi_{\mathrm{new}}(\cdot\mid s)
        =
        \arg\min_{\pi'\in\Pi}
        \Bigg[
            &\alpha D_{\mathrm{KL}}\left(
                \pi'(\cdot\mid s)
                \,\bigg\|\,
                \frac{\exp(Q_G^{\pi_{\mathrm{old}}}(s,\cdot)/\alpha)}
                     {Z(s)}
            \right) \\
            &+ \lambda D_{\mathrm{KL}}\left(
                \pi'(\cdot\mid s)
                \| \pi_G(\cdot\mid s)
            \right)
        \Bigg],
    \end{aligned}
    \label{JpiGSAC}
\end{equation}
where $Z(s)$ is the partition function. The first term encourages the selection of actions with higher soft action values, while the second term guides the policy toward the selected demonstrator.

Expanding the KL-divergence terms and removing the partition function, which is independent of the policy being optimized, gives the equivalent optimization problem
\begin{equation}
    \pi_{\mathrm{new}}(\cdot\mid s)
    =
    \arg\max_{\pi'\in\Pi}
    V_G(\pi',Q_G^{\pi_{\mathrm{old}}};s).
    \label{guided_policy_improvement}
\end{equation}

When optimizing over all possible action distributions, this objective admits a closed-form solution:
\begin{equation}
    \pi_{\mathrm{new}}(a\mid s)
    =
    \frac{
        \exp\left(
            \frac{Q_G^{\pi_{\mathrm{old}}}(s,a)}
                 {\alpha+\lambda}
        \right)
        \pi_G(a\mid s)^{\frac{\lambda}{\alpha+\lambda}}
    }{
        \displaystyle\sum_{a'\in\mathcal{A}}
        \exp\left(
            \frac{Q_G^{\pi_{\mathrm{old}}}(s,a')}
                 {\alpha+\lambda}
        \right)
        \pi_G(a'\mid s)^{\frac{\lambda}{\alpha+\lambda}}
    }.
    \label{guided_closed_form}
\end{equation}

This expression follows by maximizing Eq.~\eqref{guided_value} subject to the normalization constraint $\sum_{a\in\mathcal{A}}\pi'(a\mid s)=1$. It illustrates how the policy improvement step combines the agent's own action-value estimates with the knowledge provided by the guide policy. For a fixed action-value function, setting $\lambda=0$ recovers the standard SAC policy improvement step, while increasing $\lambda$ gives more influence to the guide policy.

We next establish the policy improvement and convergence properties of the proposed formulation.

\medskip
\noindent\textbf{Lemma 1 (Guided Soft Policy Improvement).}
\textit{Under the assumptions of the finite tabular setting described above, let $\pi_{\mathrm{new}}$ be obtained from $\pi_{\mathrm{old}}$ through exact policy improvement using Eq.~\eqref{JpiGSAC}. Then}
\begin{equation}
    Q_G^{\pi_{\mathrm{old}}}(s,a)
    \leq
    Q_G^{\pi_{\mathrm{new}}}(s,a),
    \qquad
    \forall (s,a)\in\mathcal{S}\times\mathcal{A}.
\end{equation}

\noindent\textit{Proof.}
Since $\pi_{\mathrm{old}}\in\Pi$, the optimality of $\pi_{\mathrm{new}}$ in Eq.~\eqref{guided_policy_improvement} implies that
\begin{equation}
    V_G(\pi_{\mathrm{old}},Q_G^{\pi_{\mathrm{old}}};s)
    \leq
    V_G(\pi_{\mathrm{new}},Q_G^{\pi_{\mathrm{old}}};s).
\end{equation}

Using the guided soft Bellman operator, we obtain
\begin{equation}
    \begin{aligned}
        Q_G^{\pi_{\mathrm{old}}}(s,a)
        &=
        r(s,a)+
        \gamma\mathbb{E}_{s'\sim P(\cdot\mid s,a)}
        \left[
            V_G(\pi_{\mathrm{old}},
            Q_G^{\pi_{\mathrm{old}}};s')
        \right]\\
        &\leq
        r(s,a)+
        \gamma\mathbb{E}_{s'\sim P(\cdot\mid s,a)}
        \left[
            V_G(\pi_{\mathrm{new}},
            Q_G^{\pi_{\mathrm{old}}};s')
        \right]\\
        &=
        \mathcal{T}_G^{\pi_{\mathrm{new}}}
        Q_G^{\pi_{\mathrm{old}}}(s,a).
    \end{aligned}
\end{equation}

Since the guided soft Bellman operator is monotone, repeatedly applying the operator yields
\begin{equation}
    \begin{aligned}
        Q_G^{\pi_{\mathrm{old}}}
        &\leq
        \mathcal{T}_G^{\pi_{\mathrm{new}}}
        Q_G^{\pi_{\mathrm{old}}}\\
        &\leq
        \left(\mathcal{T}_G^{\pi_{\mathrm{new}}}\right)^2
        Q_G^{\pi_{\mathrm{old}}}
        \leq \cdots.
    \end{aligned}
\end{equation}

By the contraction property, this sequence converges to the unique fixed point $Q_G^{\pi_{\mathrm{new}}}$. Therefore,
\begin{equation}
    Q_G^{\pi_{\mathrm{old}}}(s,a)
    \leq
    Q_G^{\pi_{\mathrm{new}}}(s,a),
    \qquad
    \forall (s,a)\in\mathcal{S}\times\mathcal{A}.
\end{equation}
\hfill$\square$

By alternating between guided soft policy evaluation and guided soft policy improvement, we obtain guided soft policy iteration, whose convergence is established in the following theorem.

\medskip
\noindent\textbf{Theorem 1 (Guided Soft Policy Iteration).}
\textit{Under the assumptions of Lemma 1, and assuming exact policy evaluation and improvement over all state-conditional action distributions, guided soft policy iteration converges to a policy $\pi_G^*$ that is optimal with respect to the guided maximum entropy objective. In particular,}
\begin{equation}
    Q_G^\pi(s,a)
    \leq
    Q_G^{\pi_G^*}(s,a),
    \qquad
    \forall\pi\in\Pi,\,
    (s,a)\in\mathcal{S}\times\mathcal{A}.
\end{equation}

\noindent\textit{Proof.}
Let $\{\pi_n\}_{n=0}^{\infty}$ denote the sequence of policies obtained by alternating between guided soft policy evaluation and policy improvement. From Lemma 1, we have
\begin{equation}
    Q_G^{\pi_n}(s,a)
    \leq
    Q_G^{\pi_{n+1}}(s,a).
\end{equation}

Since rewards are bounded, the state and action spaces are finite, and the guide policy has full support, the guided soft action-value functions are bounded. Consequently, the monotonically increasing sequence $\{Q_G^{\pi_n}\}_{n=0}^{\infty}$ converges to a limiting action-value function $Q_\infty$.

To establish the optimality of this limit, we define the guided soft Bellman optimality operator as
\begin{equation}
    \begin{aligned}
        \mathcal{T}_G^*Q(s,a)
        =
        r(s,a)+
        \gamma\mathbb{E}_{s'\sim P(\cdot\mid s,a)}
        \left[
            \max_{\pi'\in\Pi}
            V_G(\pi',Q;s')
        \right].
    \end{aligned}
\end{equation}

For any two action-value functions $Q_1$ and $Q_2$, the operator satisfies
\begin{equation}
    \left\|
        \mathcal{T}_G^*Q_1-
        \mathcal{T}_G^*Q_2
    \right\|_\infty
    \leq
    \gamma\|Q_1-Q_2\|_\infty.
\end{equation}
Hence, $\mathcal{T}_G^*$ is a contraction and admits a unique fixed point, denoted by $Q_G^*$.

By exact policy improvement and the monotonicity established in Lemma 1,
\begin{equation}
    Q_G^{\pi_n}
    \leq
    \mathcal{T}_G^*Q_G^{\pi_n}
    \leq
    Q_G^{\pi_{n+1}}.
\end{equation}

Taking the limit as $n\rightarrow\infty$ and using the continuity of $\mathcal{T}_G^*$, we obtain
\begin{equation}
    Q_\infty=\mathcal{T}_G^*Q_\infty.
\end{equation}

By the uniqueness of the fixed point, $Q_\infty=Q_G^*$. Furthermore, the closed-form policy improvement solution in Eq.~\eqref{guided_closed_form} is continuous with respect to $Q$. Therefore, as $Q_G^{\pi_n}$ converges to $Q_G^*$, the sequence of policies converges to the corresponding optimal guided soft policy $\pi_G^*$, satisfying $Q_G^{\pi_G^*}=Q_G^*$.

Finally, for any policy $\pi\in\Pi$, we have
\begin{equation}
    \mathcal{T}_G^\pi Q_G^*
    \leq
    \mathcal{T}_G^*Q_G^*
    =
    Q_G^*.
\end{equation}

Repeated application of $\mathcal{T}_G^\pi$ and its contraction property yield
\begin{equation}
    Q_G^\pi(s,a)
    \leq
    Q_G^{\pi_G^*}(s,a),
    \qquad
    \forall\pi\in\Pi,\,
    (s,a)\in\mathcal{S}\times\mathcal{A}.
\end{equation}
\hfill$\square$

These results establish the policy improvement and convergence properties of guided soft policy iteration for a fixed guide policy. In the following subsections, we extend this formulation to continuous control, where the policy and action-value function are approximated using neural networks and the guide policy is dynamically selected throughout training.
\subsection{Updating Demonstrators}

The available demonstrator policies are initially trained to perform tasks that may differ from the target task of the learning agent. Although these policies may contain useful knowledge, directly using them as guide policies may limit their effectiveness due to differences in their original objectives.

To address this issue, we allow each demonstrator policy to adapt to the target task throughout training. For each demonstrator policy $\pi_{\phi_i}$, we initialize a corresponding critic $Q_{\theta_i}$. Both the policy and its critic are updated using the standard SAC objectives in Eqs.~\eqref{JpiSAC} and~\eqref{JQSAC}, respectively.

All updates are performed using experiences sampled from the shared replay buffer $D$, which contains transitions collected by the learning agent. Consequently, the demonstrator policies are adapted using the reward function of the target task rather than their original reward functions.

The intuition behind this step is that different demonstrator policies provide different starting points in the policy space. By adapting these policies to the target task, we may obtain useful guide policies even when the original demonstrators do not perform well on the target task. Furthermore, since SAC is an off-policy algorithm, these updates do not require additional interactions between the demonstrators and the environment.
\subsection{Evaluating Demonstrators and Selecting a Guide Policy}

Since the demonstrators may have different objectives and levels of expertise, their usefulness to the learning agent can vary throughout training. Therefore, rather than relying on a predefined demonstrator, GSAC evaluates the available policies and dynamically selects a guide policy.

We estimate the utility of each demonstrator policy using the experiences collected by the learning agent. Specifically, we use an importance-sampling-based score that reweights the observed rewards according to the likelihood of the corresponding actions under the demonstrator policy:
\begin{equation}
    \widehat{U}(\pi_{\phi_i})
    =
    \mathbb{E}_{(s_t,a_t,r_t)\sim D}
    \left[
        \frac{\pi_{\phi_i}(a_t\mid s_t)}
             {\pi_\phi(a_t\mid s_t)}
        r_t
    \right],
    \label{eu}
\end{equation}
where $\pi_\phi$ is the policy of the learning agent and $\pi_{\phi_i}$ is the policy of the $i$-th demonstrator. This score provides a measure of how useful the demonstrator's actions may be under the reward function of the target task, based on the available experiences. In practice, we use it as a proxy for policy utility rather than an estimate of the full discounted return.

The utility of the learning agent is estimated using the same samples:
\begin{equation}
    \widehat{U}(\pi_\phi)
    =
    \mathbb{E}_{(s_t,a_t,r_t)\sim D}[r_t].
\end{equation}

We select the policy with the highest estimated utility among the demonstrator policies and the policy of the learning agent:
\begin{equation}
    \pi_G =
    \arg\max_{\pi\in\Pi_d\cup\{\pi_\phi\}}
    \widehat{U}(\pi).
    \label{guide_selection}
\end{equation}

Including the learning agent's policy in this comparison allows GSAC to avoid relying on demonstrators when none of them provides useful guidance according to the estimated utility. If the learning agent's policy is selected, the guidance term is disabled and the agent continues learning using the standard SAC objective.

This selection mechanism allows the influence of different demonstrators to change throughout training. A demonstrator that provides useful guidance at an early stage may no longer be beneficial as the learning agent improves. Similarly, a previously unsuitable demonstrator may become useful after being adapted to the target task.
\subsection{GSAC Actor and Critic Objectives}

We extend guided soft policy iteration to continuous state and action spaces by parameterizing the policy and action-value function using neural networks. Similar to SAC, the learning agent consists of a stochastic actor $\pi_\phi$ and a critic $Q_\theta$. Unlike standard SAC, however, both networks are updated using objectives that incorporate information from the selected guide policy.

The critic is trained by minimizing the guided soft Bellman residual:
\begin{equation}
    J_Q^{\mathrm{GSAC}}(\theta)
    =
    \mathbb{E}_{(s_t,a_t,r_t,s_{t+1})\sim D}
    \left[
        \frac{1}{2}
        \left(
            Q_\theta(s_t,a_t)
            - \hat{Q}_G(s_t,a_t)
        \right)^2
    \right],
    \label{JQGSAC}
\end{equation}
where the target action value is given by
\begin{equation}
    \hat{Q}_G(s_t,a_t)
    =
    r_t+\gamma V^{\mathrm{GSAC}}(s_{t+1}),
\end{equation}
and the guided soft state-value function is defined as
\begin{equation}
    \begin{aligned}
        V^{\mathrm{GSAC}}(s_t)
        =
        \mathbb{E}_{a_t\sim\pi_\phi(\cdot\mid s_t)}
        \Big[
            &Q_{\bar{\theta}}(s_t,a_t)
            - \alpha\log\pi_\phi(a_t\mid s_t) \\
            &-\lambda
            \log\frac{\pi_\phi(a_t\mid s_t)}
                      {\pi_G(a_t\mid s_t)}
        \Big],
    \end{aligned}
\end{equation}
where $\bar{\theta}$ denotes the parameters of the target critic. For terminal transitions, the bootstrapped state-value term is omitted.

Following the policy improvement objective in Eq.~\eqref{JpiGSAC}, we define the actor objective as
\begin{equation}
    \begin{aligned}
        J_\pi^{\mathrm{GSAC}}(\phi)
        =
        \mathbb{E}_{s_t\sim D}
        \Bigg[
            &\alpha D_{\mathrm{KL}}\left(
                \pi_\phi(\cdot\mid s_t)
                \,\bigg\|\,
                \frac{\exp(Q_\theta(s_t,\cdot)/\alpha)}
                     {Z_\theta(s_t)}
            \right) \\
            &+ \lambda D_{\mathrm{KL}}\left(
                \pi_\phi(\cdot\mid s_t)
                \| \pi_G(\cdot\mid s_t)
            \right)
        \Bigg].
    \end{aligned}
    \label{actor_GSAC}
\end{equation}

Since the partition function is independent of the policy parameters, the actor objective can equivalently be written, up to an additive constant, as
\begin{equation}
    \begin{aligned}
        J_\pi^{\mathrm{GSAC}}(\phi)
        =
        \mathbb{E}_{s_t\sim D,\,a_t\sim\pi_\phi(\cdot\mid s_t)}
        \Big[
            &\alpha\log\pi_\phi(a_t\mid s_t)
            - Q_\theta(s_t,a_t) \\
            &+ \lambda\log
            \frac{\pi_\phi(a_t\mid s_t)}
                 {\pi_G(a_t\mid s_t)}
        \Big].
    \end{aligned}
    \label{actor_GSAC_expanded}
\end{equation}

The first two terms correspond to the standard SAC actor objective, while the additional term encourages the learning agent to remain close to the selected guide policy. The guide policy is held fixed during each actor update. When the learning agent's own policy is selected as the guide, we set the guidance coefficient to zero for both actor and critic updates, recovering the standard SAC objectives.

This formulation allows the learning agent to benefit from the guide policy without being restricted to its behavior. The agent continues to optimize its own action-value function while using the guide policy to direct its exploration. The following theorem characterizes the influence of the guidance term on the resulting policy.

\medskip
\noindent\textbf{Theorem 2 (Effect of Policy Guidance).}
\textit{Let $\pi_{\mathrm{SAC}}$ and $\pi_{\mathrm{GSAC}}$ denote the exact optimizers of the SAC and GSAC policy objectives at a given state $s$, respectively, for the same fixed action-value function and policy class. For a fixed guide policy $\pi_G$, assuming $\lambda>0$ and finite objective values,}
\begin{equation}
    D_{\mathrm{KL}}\left(
        \pi_{\mathrm{GSAC}}(\cdot\mid s)
        \| \pi_G(\cdot\mid s)
    \right)
    \leq
    D_{\mathrm{KL}}\left(
        \pi_{\mathrm{SAC}}(\cdot\mid s)
        \| \pi_G(\cdot\mid s)
    \right).
\end{equation}

\noindent\textit{Proof.}
For a given state $s$, we define the standard SAC policy objective as
\begin{equation}
    \mathcal{L}(\pi)
    =
    \alpha D_{\mathrm{KL}}\left(
        \pi(\cdot\mid s)
        \,\bigg\|\,
        \frac{\exp(Q_\theta(s,\cdot)/\alpha)}
             {Z_\theta(s)}
    \right),
\end{equation}
and the guidance term as
\begin{equation}
    \mathcal{R}_G(\pi)
    =
    D_{\mathrm{KL}}\left(
        \pi(\cdot\mid s)\|\pi_G(\cdot\mid s)
    \right).
\end{equation}

The optimizers of the SAC and GSAC policy objectives are therefore given by
\begin{equation}
    \pi_{\mathrm{SAC}}
    =
    \arg\min_{\pi\in\Pi}\mathcal{L}(\pi)
\end{equation}
and
\begin{equation}
    \pi_{\mathrm{GSAC}}
    =
    \arg\min_{\pi\in\Pi}
    \left[
        \mathcal{L}(\pi)+
        \lambda\mathcal{R}_G(\pi)
    \right].
\end{equation}

By the optimality of $\pi_{\mathrm{SAC}}$, we have
\begin{equation}
    \mathcal{L}(\pi_{\mathrm{SAC}})
    \leq
    \mathcal{L}(\pi_{\mathrm{GSAC}}).
\end{equation}

Similarly, by the optimality of $\pi_{\mathrm{GSAC}}$,
\begin{equation}
    \begin{aligned}
        \mathcal{L}(\pi_{\mathrm{GSAC}})
        +\lambda\mathcal{R}_G(\pi_{\mathrm{GSAC}})
        \leq
        \mathcal{L}(\pi_{\mathrm{SAC}})
        +\lambda\mathcal{R}_G(\pi_{\mathrm{SAC}}).
    \end{aligned}
\end{equation}

Combining these inequalities gives
\begin{equation}
    \begin{aligned}
        \lambda\left[
            \mathcal{R}_G(\pi_{\mathrm{GSAC}})
            -\mathcal{R}_G(\pi_{\mathrm{SAC}})
        \right]
        &\leq
        \mathcal{L}(\pi_{\mathrm{SAC}})
        -\mathcal{L}(\pi_{\mathrm{GSAC}})\\
        &\leq 0.
    \end{aligned}
\end{equation}

Since $\lambda>0$, we obtain
\begin{equation}
    D_{\mathrm{KL}}\left(
        \pi_{\mathrm{GSAC}}(\cdot\mid s)
        \| \pi_G(\cdot\mid s)
    \right)
    \leq
    D_{\mathrm{KL}}\left(
        \pi_{\mathrm{SAC}}(\cdot\mid s)
        \| \pi_G(\cdot\mid s)
    \right).
\end{equation}
\hfill$\square$

An immediate consequence of Theorem 2 is that when the guide policy is an optimal policy, $\pi_G=\pi^*$, we have
\begin{equation}
    D_{\mathrm{KL}}\left(
        \pi_{\mathrm{GSAC}}(\cdot\mid s)
        \| \pi^*(\cdot\mid s)
    \right)
    \leq
    D_{\mathrm{KL}}\left(
        \pi_{\mathrm{SAC}}(\cdot\mid s)
        \| \pi^*(\cdot\mid s)
    \right),
\end{equation}
provided that the corresponding objectives are finite.

This result shows that incorporating guidance from an optimal policy produces a policy that is at least as close to the optimal policy in terms of KL-divergence as the policy obtained using the standard SAC objective. Although proximity in KL-divergence does not necessarily imply a higher expected return, this property motivates the use of suitable demonstrator policies to guide learning.
\subsection{Overall Algorithm}

Algorithm~\ref{alg:cap} summarizes the overall training procedure of GSAC. At each iteration, the learning agent interacts with the environment using its current policy and stores the resulting transitions in the shared replay buffer. A batch of experiences is then sampled to update the demonstrator policies and their corresponding critics using the standard SAC objectives.

After these updates, the demonstrator policies are evaluated alongside the learning agent's policy to determine whether a suitable guide policy is available. The selected guide policy is subsequently used to update the actor and critic of the learning agent. When no demonstrator is estimated to outperform the learning agent, the guidance term is disabled for the current iteration.

This procedure allows GSAC to adapt and reuse knowledge from multiple demonstrators without requiring additional environment interactions or prior knowledge of their relevance to the target task.

\begin{algorithm}[t]
    \caption{Guided Soft Actor-Critic (GSAC)}
    \label{alg:cap}
    \begin{algorithmic}[1]
        \Require Demonstrator policies $\Pi_d=\{\pi_{\phi_1},\ldots,\pi_{\phi_k}\}$, entropy coefficient $\alpha$, guidance coefficient $\lambda$, learning rates $\eta_\pi,\eta_Q$, target update rate $\kappa$

        \State Initialize learner actor $\phi$ and critic $\theta$
        \State Initialize demonstrator critics $\{\theta_i\}_{i=1}^{k}$
        \State Initialize target critics $\bar{\theta}\gets\theta$ and $\bar{\theta}_i\gets\theta_i$
        \State Initialize shared replay buffer $D$

        \For{each training iteration}
            \State Interact with the environment using $\pi_\phi$
            \State Store collected transitions in $D$
            \State Sample a batch $\mathcal{B}$ from $D$

            \For{each demonstrator $i=1,\ldots,k$}
                \State $\theta_i \gets \theta_i -
                \eta_Q\nabla_{\theta_i}J_Q^{\mathrm{SAC}}(\theta_i)$
                \State $\phi_i \gets \phi_i -
                \eta_\pi\nabla_{\phi_i}J_\pi^{\mathrm{SAC}}(\phi_i)$
                \State $\bar{\theta}_i\gets
                \kappa\theta_i+(1-\kappa)\bar{\theta}_i$
            \EndFor

            \State Evaluate policies in $\Pi_d\cup\{\pi_\phi\}$ using $\mathcal{B}$
            \State $\pi_G\gets
            \arg\max_{\pi\in\Pi_d\cup\{\pi_\phi\}}
            \widehat{U}(\pi)$

            \If{$\pi_G=\pi_\phi$}
                \State $\lambda_{\mathrm{eff}}\gets 0$
            \Else
                \State $\lambda_{\mathrm{eff}}\gets\lambda$
            \EndIf

            \State Update learner critic using $\lambda_{\mathrm{eff}}$:
            \State $\theta\gets\theta-
            \eta_Q\nabla_\theta J_Q^{\mathrm{GSAC}}(\theta)$

            \State Update learner actor using $\lambda_{\mathrm{eff}}$:
            \State $\phi\gets\phi-
            \eta_\pi\nabla_\phi J_\pi^{\mathrm{GSAC}}(\phi)$

            \State $\bar{\theta}\gets
            \kappa\theta+(1-\kappa)\bar{\theta}$
        \EndFor
    \end{algorithmic}
\end{algorithm}
\section{Experiments}

We evaluate GSAC on a robotic manipulation task under three different settings, aiming to answer the following research questions:
\begin{itemize}
    \item Can GSAC improve learning by leveraging heterogeneous demonstrators that perform different tasks?
    \item Can GSAC maintain its learning performance in the presence of poor demonstrators?
    \item Can GSAC benefit from expert demonstrators performing the target task?
\end{itemize}

We first describe the experimental environments, baselines, and implementation details, followed by an analysis of the results for each research question.

\subsection{Environment Setup}

To evaluate GSAC, we designed four robotic manipulation environments using the PyBullet physics simulator \cite{coumans2016pybullet}. All environments use a Franka Panda robotic arm and share the same state and action spaces, but differ in their objectives:
\begin{itemize}
    \item \textbf{E1 - Reach:} The robotic arm must move its end-effector to a specified target position.
    \item \textbf{E2 - Reach with obstacle avoidance:} The robotic arm must reach a target position while avoiding an obstacle.
    \item \textbf{E3 - Push:} The robotic arm must push a box toward a specified target position.
    \item \textbf{E4 - Pick and place:} The robotic arm must pick up a box and place it at a specified target position.
\end{itemize}

The pick-and-place task (E4) serves as the target task throughout our experiments, while the remaining environments are used to train heterogeneous demonstrator policies. The pick-and-place environment is designed such that the target cannot be reached by simply pushing the box, requiring the agent to learn how to grasp and relocate it.

\begin{figure}[t]
    \centering
    \includegraphics[width=0.8\textwidth]{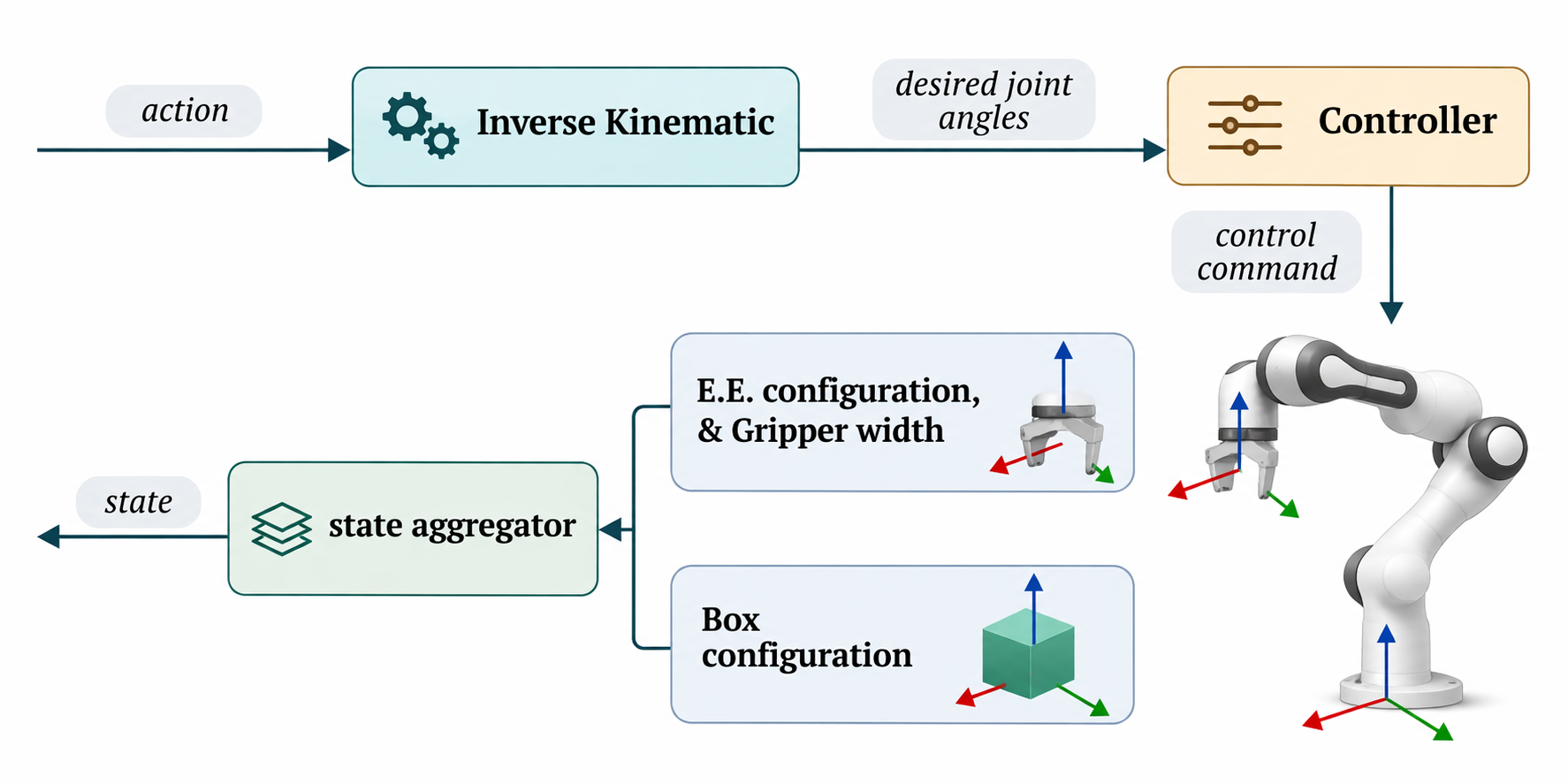}
    \caption{Overview of the robotic manipulation environment implemented in PyBullet. Actions are converted into desired joint angles through inverse kinematics and executed using a position controller. The end-effector configuration, gripper width, and box configuration are used to construct the resulting state.}
    \label{env}
\end{figure}

Figure~\ref{env} illustrates the overall structure of the environment. Following a formulation similar to Panda-Gym \cite{gallouédec2021pandagym}, an action specifies changes in the end-effector configuration and gripper width. Inverse kinematics is used to compute the desired joint angles, which are then passed to the position controller provided by PyBullet. After executing the action, the environment computes the next state and the corresponding reward. All four environments follow the same control pipeline, with task-specific reward functions defining their respective objectives.

\subsection{Baselines and Implementation Details}

We compare GSAC against two reinforcement learning methods:
\begin{itemize}
    \item \textbf{SAC} \cite{haarnoja2018soft}: The standard Soft Actor-Critic algorithm, which learns solely from its own interactions with the environment. We use the same shared hyperparameters for SAC and GSAC to ensure a fair comparison.
    \item \textbf{TS2C} \cite{xue2023guarded}: A reinforcement learning method designed to incorporate imperfect demonstrations while limiting the negative influence of poorly performing teachers. We use the hyperparameter settings reported in the original work.
\end{itemize}

Each episode has a maximum length of 400 environment steps. Upon successfully completing the task, the agent receives an additional reward of 100. Each training run consists of 2,500 episodes, and every experiment is repeated independently 10 times.

We evaluate learning performance using two metrics: episodic reward and episode length. Episodic reward measures the cumulative reward obtained by the agent, while episode length provides an indication of how quickly the agent completes the task. Unless otherwise stated, solid lines represent the mean across 10 independent runs, and shaded regions indicate the standard error of the mean.

\subsection{Results}

\subsubsection{Learning from Heterogeneous Demonstrators}

We first investigate whether GSAC can benefit from demonstrators that pursue different objectives from the learning agent. To this end, we provide the learning agent with three demonstrator policies trained to solve E1, E2, and E3, while the learning agent aims to solve the pick-and-place task (E4).

Although none of these demonstrators is trained to perform the target task, their policies may contain useful knowledge about reaching objects, avoiding obstacles, and interacting with objects. This setting resembles a learning process in which an agent acquires knowledge from others performing different but potentially related tasks.

\begin{figure}[t]
    \centering
    \includegraphics[width=\textwidth]{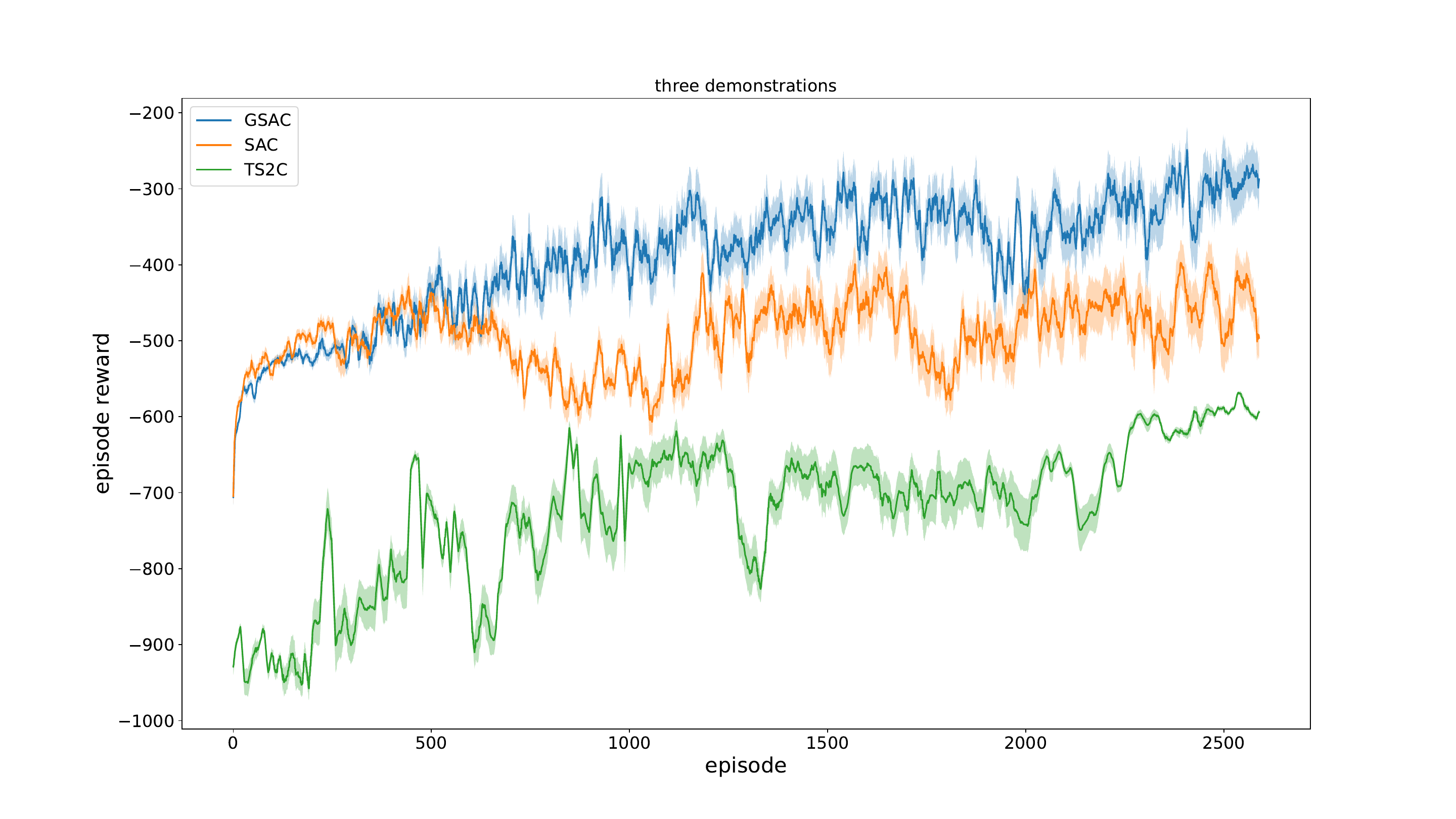}
    \caption{Episodic reward of GSAC, SAC, and TS2C in the presence of three heterogeneous demonstrators.}
    \label{3demo}
\end{figure}

\begin{figure}[t]
    \centering
    \includegraphics[width=\textwidth]{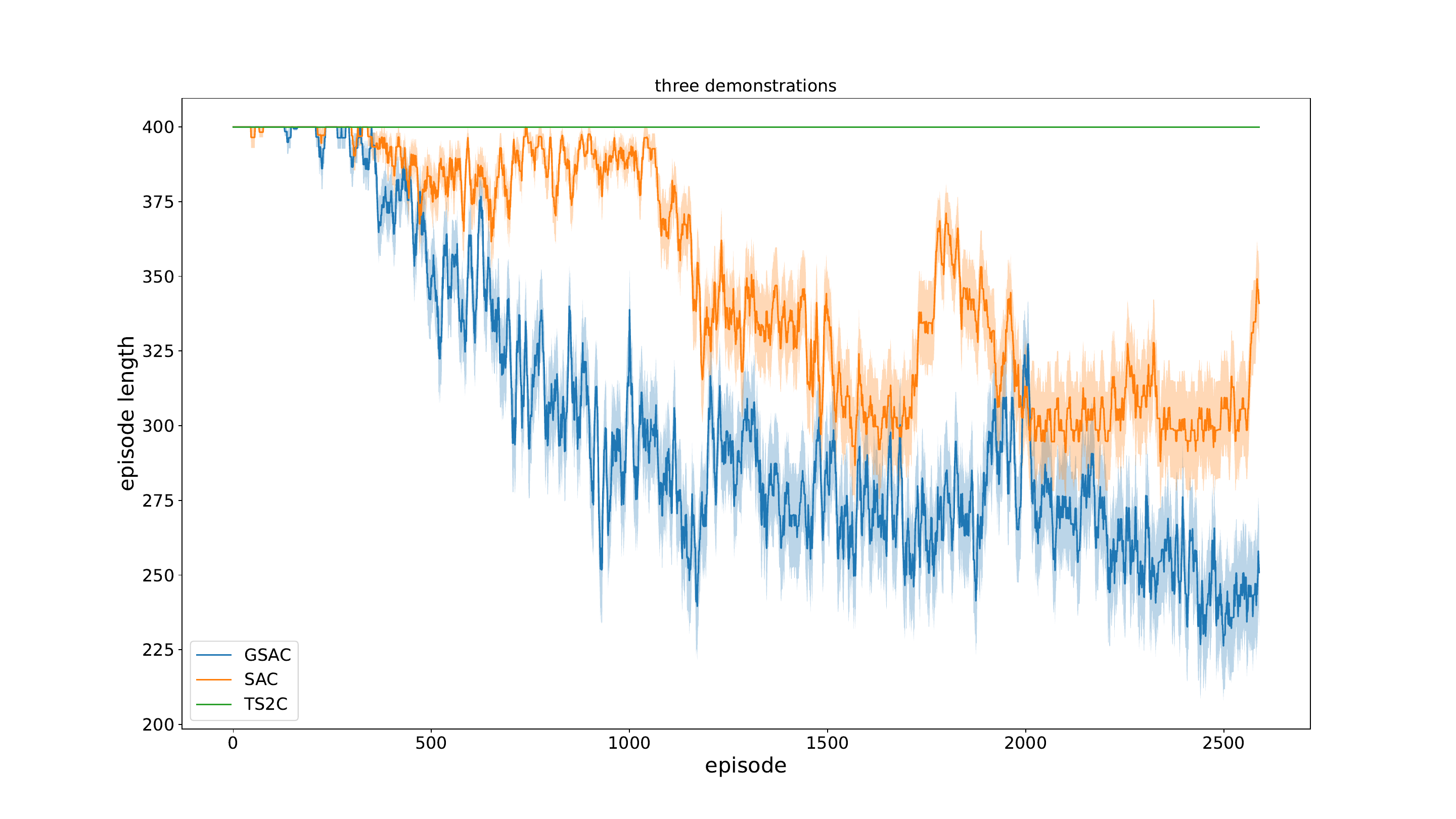}
    \caption{Episode length of GSAC, SAC, and TS2C in the presence of three heterogeneous demonstrators.}
    \label{3demolen}
\end{figure}

As shown in Fig.~\ref{3demo}, GSAC achieves higher episodic rewards than the baselines during training. A similar improvement can be observed in Fig.~\ref{3demolen}, where GSAC achieves shorter episode lengths earlier in training. These results suggest that knowledge acquired from demonstrators performing different tasks can help the agent learn the target task more effectively.

\begin{figure}[t]
    \centering
    \includegraphics[width=\textwidth]{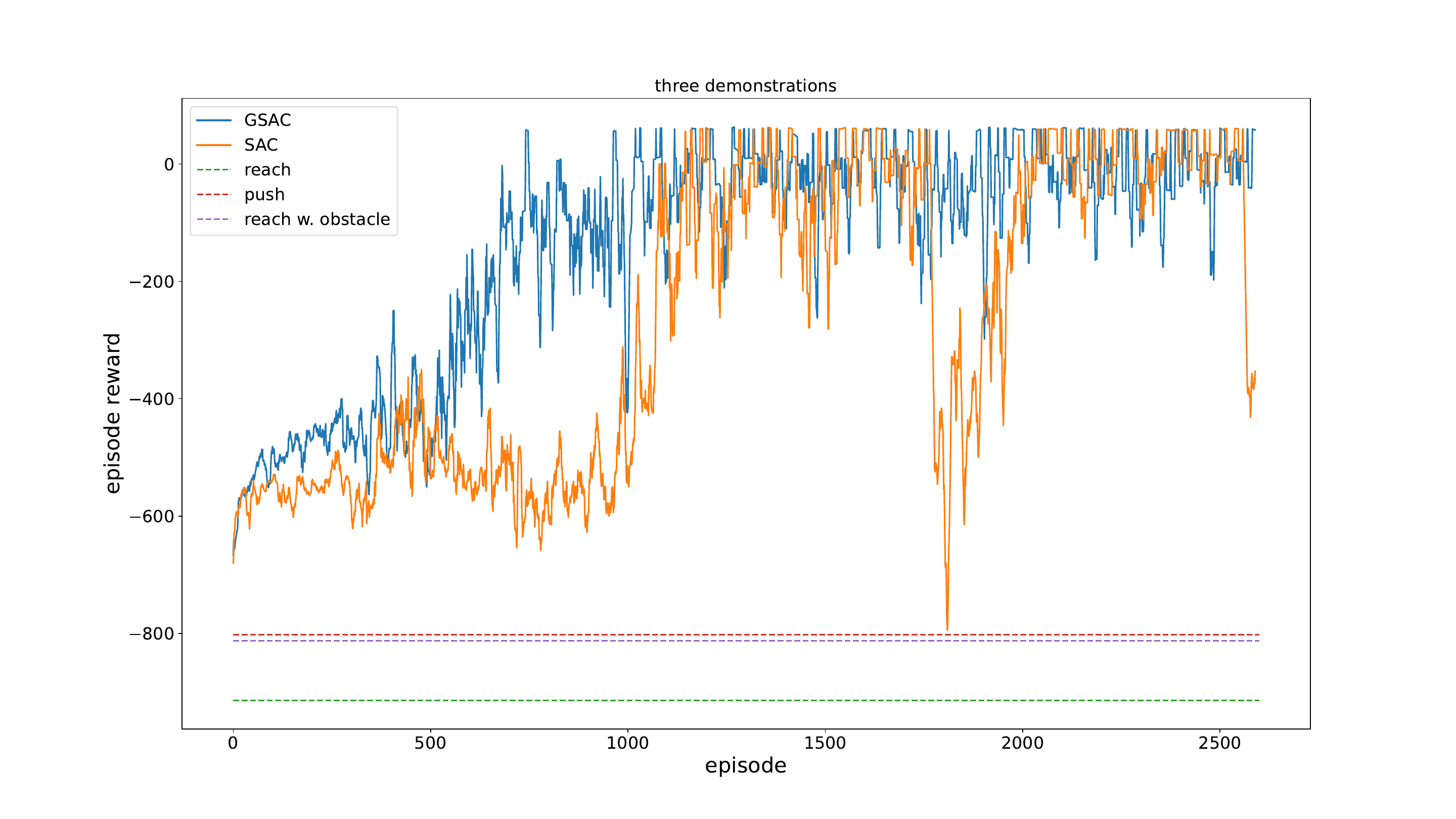}
    \caption{Episodic reward of the best-performing runs of GSAC and SAC, alongside the performance of the three original demonstrator policies on the target task.}
    \label{3demobest}
\end{figure}

\begin{figure}[t]
    \centering
    \includegraphics[width=\textwidth]{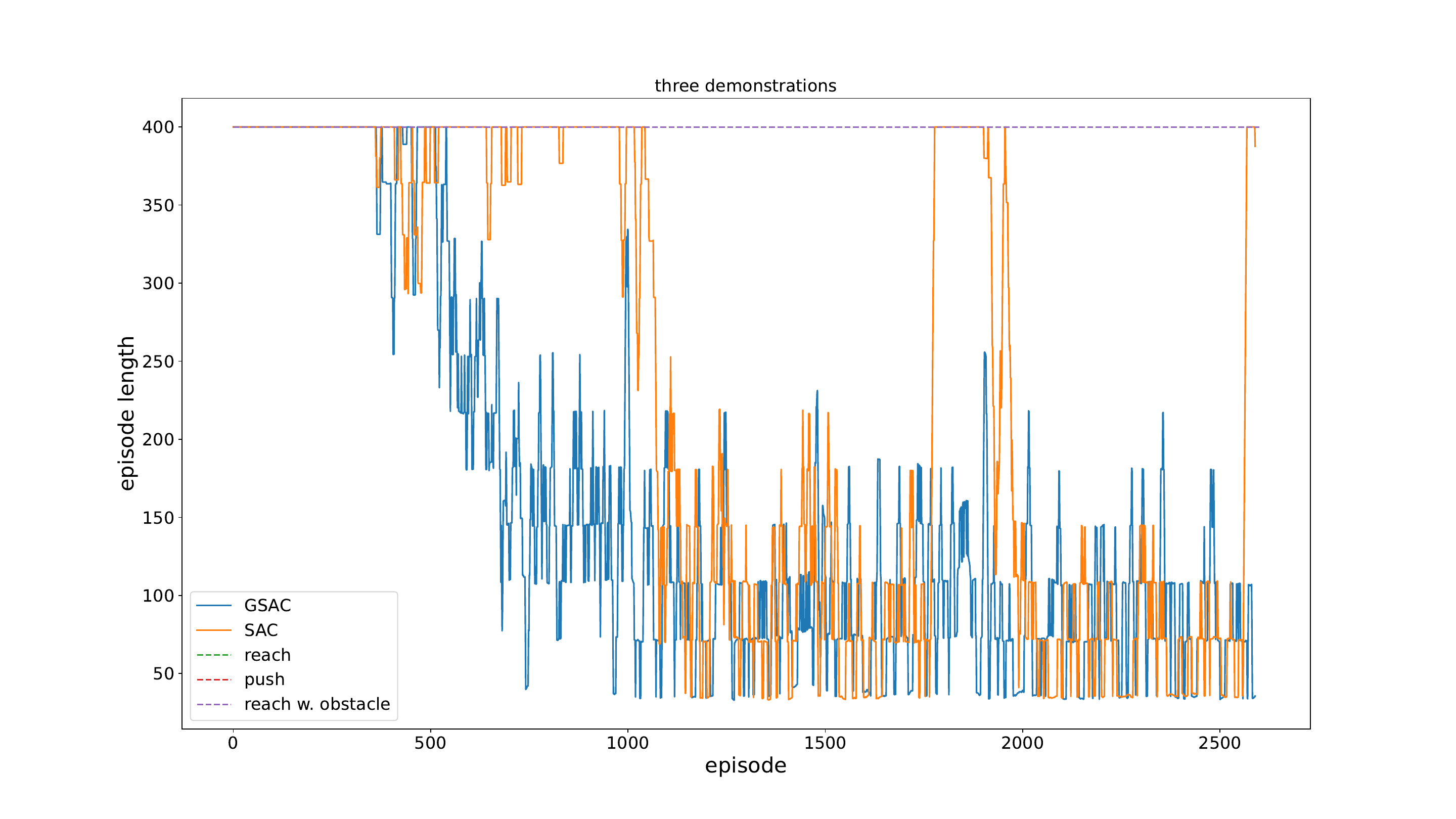}
    \caption{Episode length of the best-performing runs of GSAC and SAC, alongside the performance of the three original demonstrator policies on the target task.}
    \label{3demolenbest}
\end{figure}

Figures~\ref{3demobest} and~\ref{3demolenbest} further illustrate the performance of the best-performing runs alongside that of the original demonstrator policies. Despite the poor performance of the demonstrators on the target task, GSAC learns a policy that substantially outperforms them. Moreover, GSAC begins solving the task earlier than standard SAC in these runs.

These observations highlight that the usefulness of a demonstrator is not necessarily determined by its original performance on the target task. Even when individual demonstrator policies are unable to solve the task, the knowledge encoded in these policies can provide useful guidance during learning.

\subsubsection{Learning from Poor Demonstrators}

An important aspect of learning from heterogeneous demonstrators is that their usefulness is not known beforehand. Consequently, the learning agent may encounter demonstrators whose behavior provides little or no useful guidance for the target task.

To investigate this scenario, we train a demonstrator on the pick-and-place environment with the objective of minimizing, rather than maximizing, the original reward function. This produces a deliberately poor demonstrator whose behavior is contrary to the objective of the learning agent.

\begin{figure}[t]
    \centering
    \includegraphics[width=\textwidth]{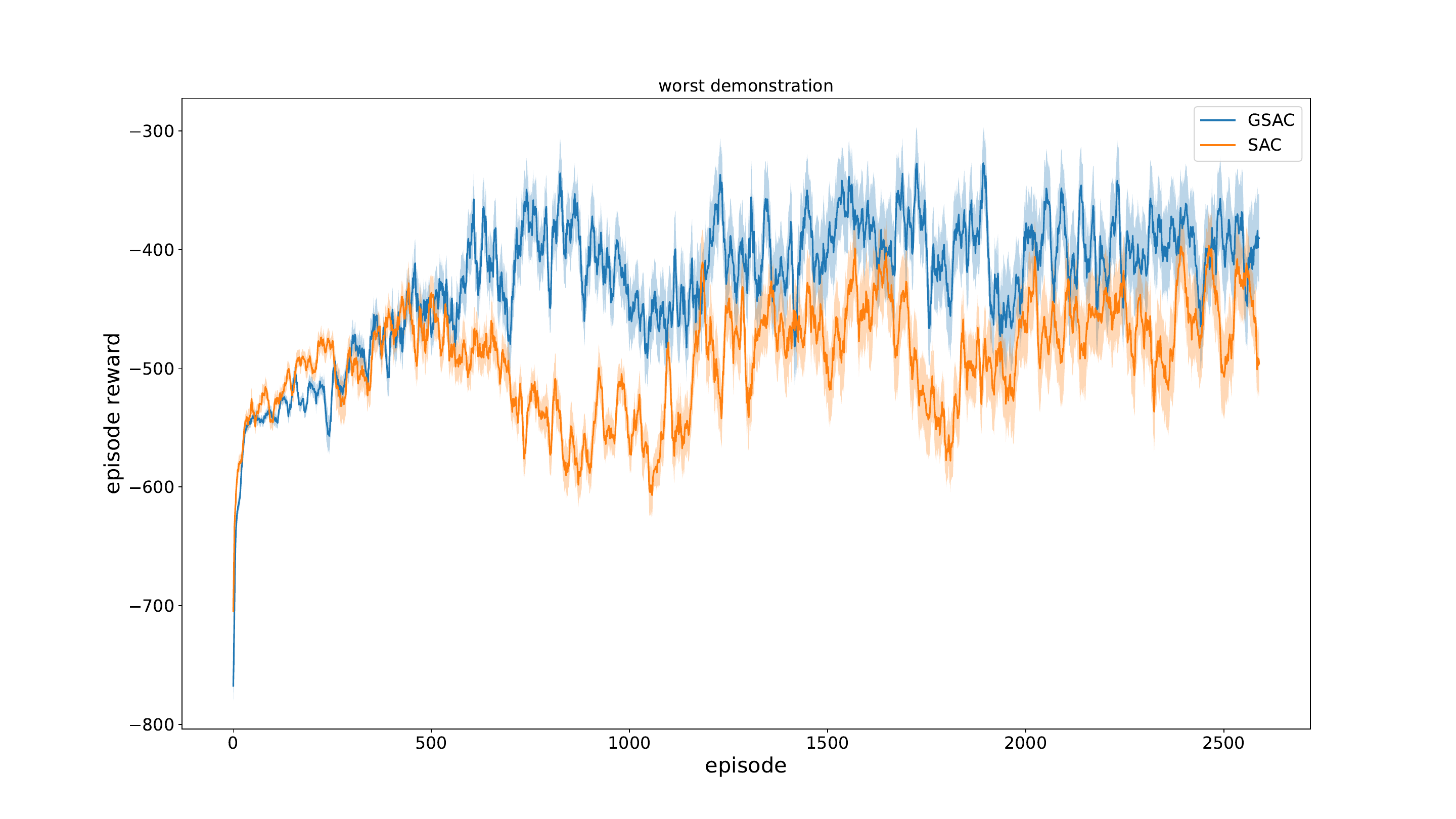}
    \caption{Episodic reward of GSAC and SAC in the presence of a deliberately poor demonstrator.}
    \label{worst}
\end{figure}

\begin{figure}[t]
    \centering
    \includegraphics[width=\textwidth]{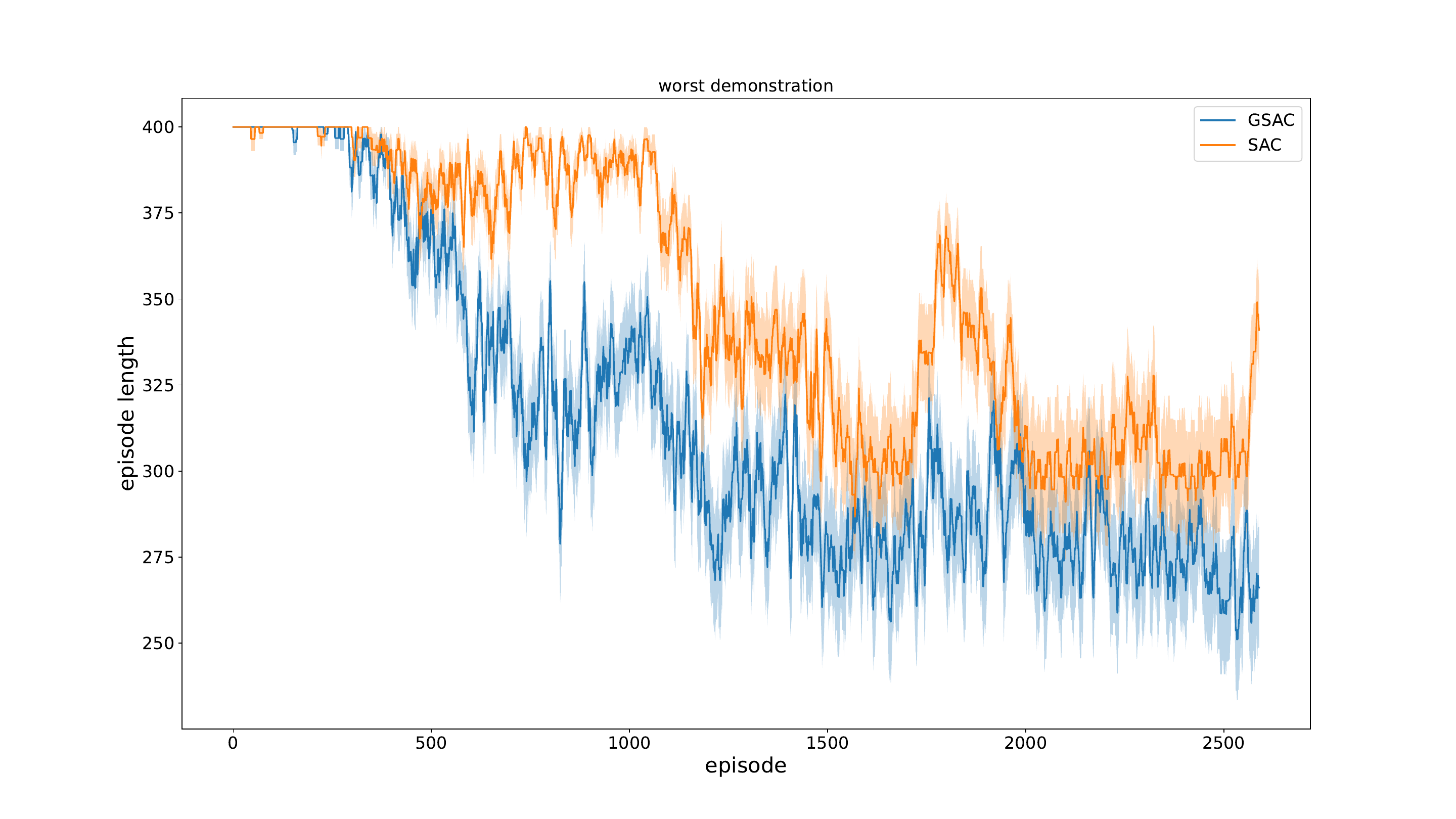}
    \caption{Episode length of GSAC and SAC in the presence of a deliberately poor demonstrator.}
    \label{worstlen}
\end{figure}

As shown in Figs.~\ref{worst} and~\ref{worstlen}, GSAC exhibits learning behavior comparable to standard SAC despite having access to a poorly performing demonstrator. This observation is consistent with our guide policy selection mechanism, which allows the learning agent to rely on its own policy whenever the demonstrator is not estimated to provide better guidance.

These results suggest that GSAC can limit the negative influence of poor demonstrators and continue learning independently when useful guidance is unavailable.

\subsubsection{Learning from Expert Demonstrators}

Finally, we investigate whether GSAC can also benefit from expert demonstrators, as commonly assumed in conventional learning from demonstrations. In this setting, we provide the learning agent with an expert policy trained to solve the same pick-and-place task.

\begin{figure}[t]
    \centering
    \includegraphics[width=\textwidth]{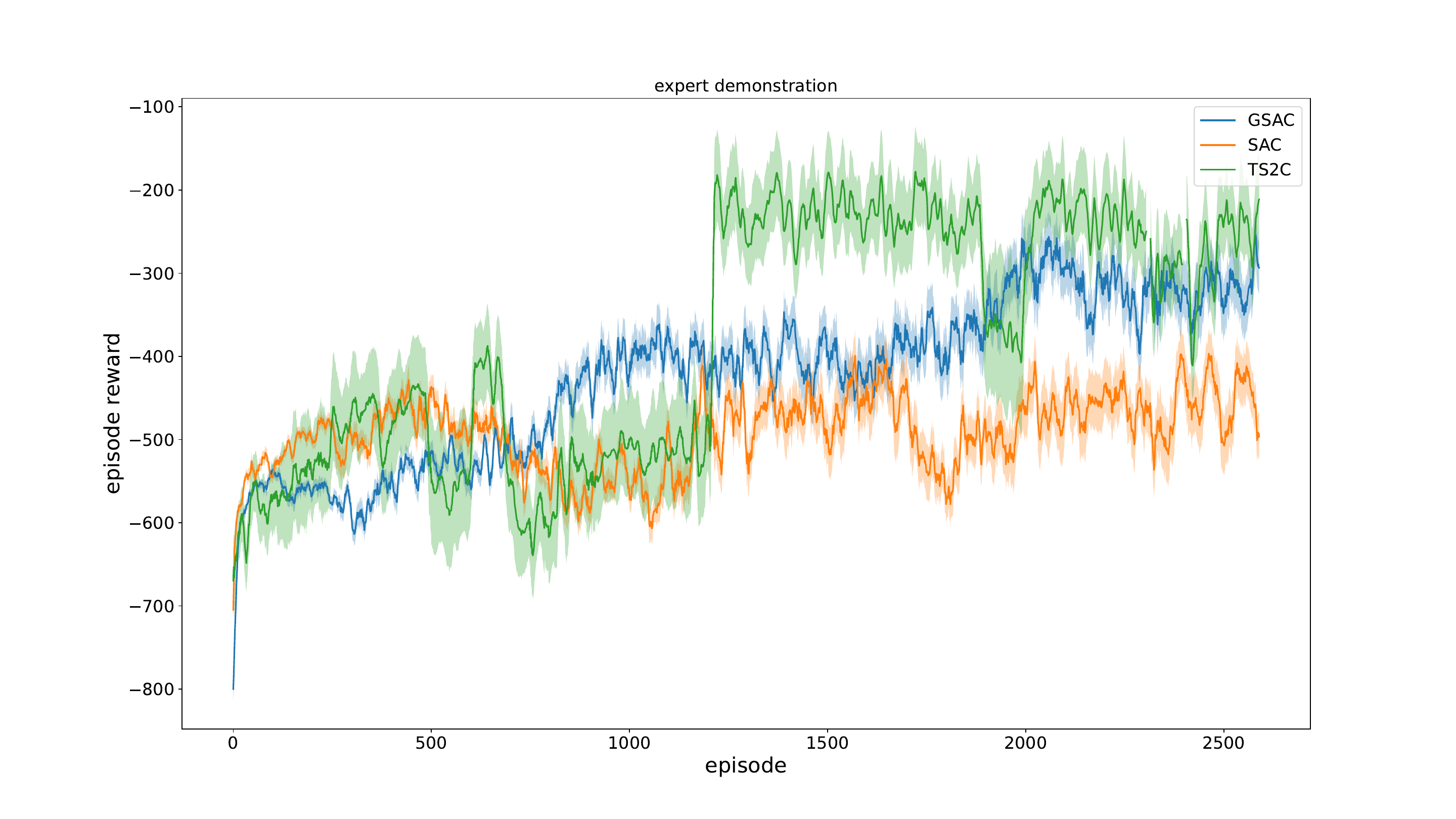}
    \caption{Episodic reward of GSAC, SAC, and TS2C in the presence of an expert demonstrator.}
    \label{expert}
\end{figure}

\begin{figure}[t]
    \centering
    \includegraphics[width=\textwidth]{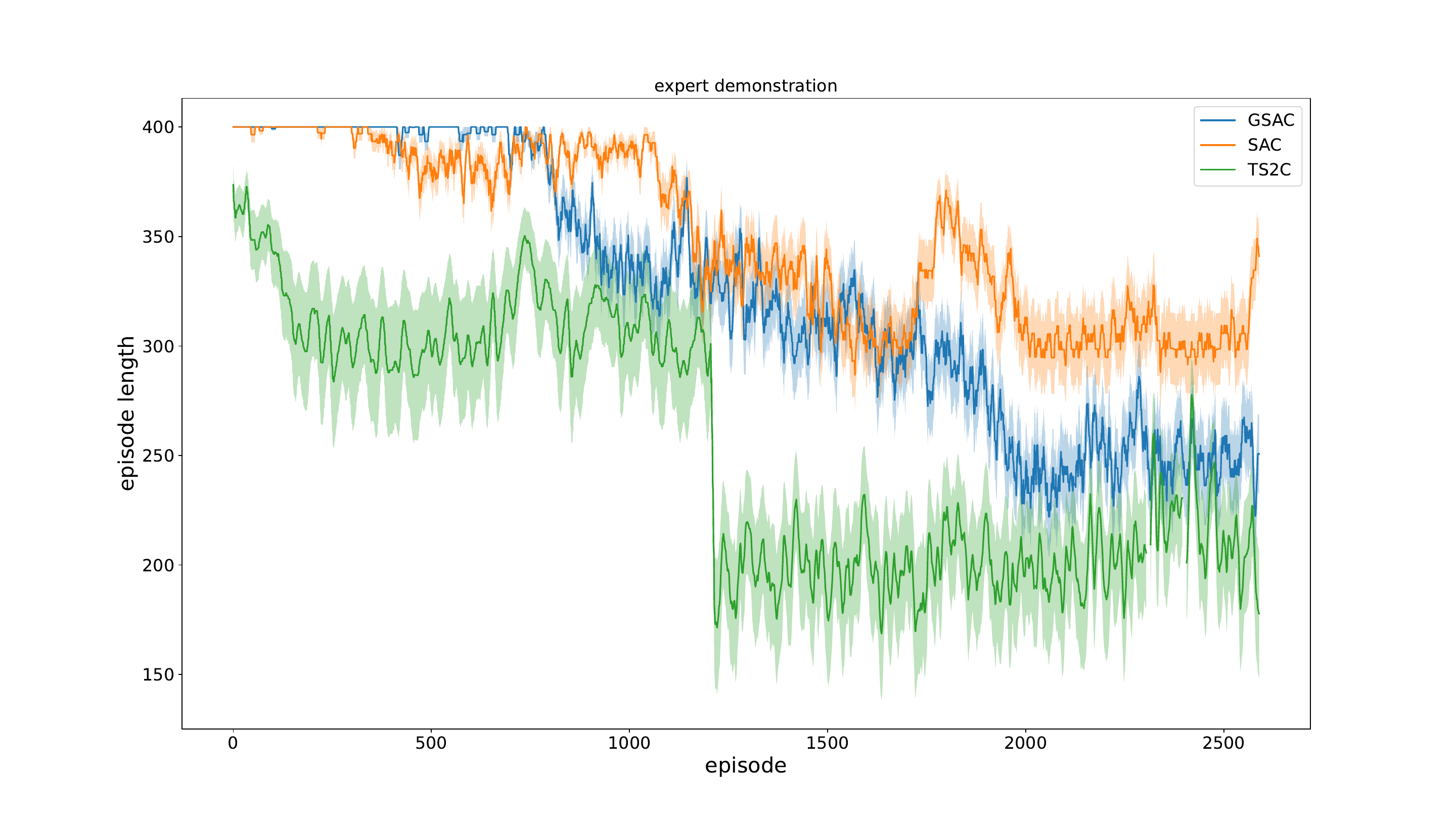}
    \caption{Episode length of GSAC, SAC, and TS2C in the presence of an expert demonstrator.}
    \label{expertlen}
\end{figure}

Figures~\ref{expert} and~\ref{expertlen} present the episodic rewards and episode lengths obtained in this setting. GSAC benefits from the expert policy, achieving higher episodic rewards and shorter episodes earlier in training compared to standard SAC.

These results demonstrate that, although GSAC is designed to accommodate heterogeneous demonstrators, it remains applicable to conventional learning from demonstrations, where expert policies performing the target task are available.

Overall, the experimental results suggest that GSAC can benefit from both heterogeneous and expert demonstrators while remaining effective in the presence of poor demonstrators. Rather than requiring demonstrations of a particular quality or relevance, GSAC dynamically determines whether the available policies can provide useful guidance throughout training.
\section{Conclusion and Future Work}

In this work, we introduced Guided Soft Actor-Critic (GSAC), a reinforcement learning method that leverages heterogeneous demonstrator policies to improve learning without requiring prior knowledge of their expertise or relevance to the target task. Inspired by the information-theoretic free energy framework, GSAC extends the actor and critic objectives of SAC by incorporating a KL-divergence regularization term that guides the learning agent toward a dynamically selected policy. By evaluating the available demonstrator policies using the learning agent's own experiences, GSAC determines when and from whom to learn, while retaining the ability to learn independently when useful guidance is unavailable.

We established the policy improvement and convergence properties of guided soft policy iteration in the tabular setting for a fixed guide policy. Our experimental results on robotic manipulation tasks showed that GSAC can improve learning using demonstrators trained on different tasks, benefit from expert demonstrators, and maintain comparable performance to standard SAC in the presence of poor demonstrators. These findings suggest that useful knowledge can be extracted from demonstrator policies even when they are unable to solve the target task themselves.

Several directions remain open for future research. First, rather than evaluating demonstrator policies globally, state-dependent evaluation could allow the learning agent to benefit from different demonstrators in different regions of the state space. Second, combining knowledge from multiple demonstrator policies instead of selecting a single guide policy may further improve learning. Third, identifying and selectively updating useful demonstrators could reduce the computational overhead associated with maintaining multiple policies. Finally, extending GSAC to settings where demonstrators and the learning agent have different state and action spaces would broaden its applicability to more diverse learning scenarios.

\bibliographystyle{plain} 
\bibliography{bibtxts}

\appendix
\section{Proof of Lemma 1}
\label{AppendixTh1}

Let $\pi_G$ be a fixed guide policy with full support. For a given action-value function $Q$, we define
\begin{equation}
    \begin{aligned}
        \mathcal{F}_G(\pi,Q;s)
        =
        \mathbb{E}_{a\sim\pi(\cdot\mid s)}
        \Big[
            &Q(s,a)-\alpha\log\pi(a\mid s)\\
            &-\lambda\log
            \frac{\pi(a\mid s)}{\pi_G(a\mid s)}
        \Big].
    \end{aligned}
    \label{eq:guided_functional}
\end{equation}

Expanding the KL-divergence terms in Eq.~\eqref{JpiGSAC} and removing the partition function, which is independent of the policy being optimized, we can equivalently express the policy improvement step as
\begin{equation}
    \pi_{\mathrm{new}}(\cdot\mid s)
    =
    \arg\max_{\pi'\in\Pi}
    \mathcal{F}_G(\pi',Q_G^{\pi_{\mathrm{old}}};s).
\end{equation}

Since $\pi_{\mathrm{old}}\in\Pi$, the optimality of $\pi_{\mathrm{new}}$ implies that
\begin{equation}
    \begin{aligned}
        \mathcal{F}_G(
            \pi_{\mathrm{old}},
            Q_G^{\pi_{\mathrm{old}}};s
        )
        \leq
        \mathcal{F}_G(
            \pi_{\mathrm{new}},
            Q_G^{\pi_{\mathrm{old}}};s
        ).
    \end{aligned}
\end{equation}

By the definition of the guided soft state-value function,
\begin{equation}
    V_G^{\pi_{\mathrm{old}}}(s)
    =
    \mathcal{F}_G(
        \pi_{\mathrm{old}},
        Q_G^{\pi_{\mathrm{old}}};s
    ).
\end{equation}

Therefore, we have
\begin{equation}
    \begin{aligned}
        Q_G^{\pi_{\mathrm{old}}}(s,a)
        &=
        r(s,a)+
        \gamma\mathbb{E}_{s'\sim P(\cdot\mid s,a)}
        \left[V_G^{\pi_{\mathrm{old}}}(s')\right]\\
        &\leq
        r(s,a)+
        \gamma\mathbb{E}_{s'\sim P(\cdot\mid s,a)}
        \left[
            \mathcal{F}_G(
                \pi_{\mathrm{new}},
                Q_G^{\pi_{\mathrm{old}}};s'
            )
        \right]\\
        &=
        \mathcal{T}_G^{\pi_{\mathrm{new}}}
        Q_G^{\pi_{\mathrm{old}}}(s,a).
    \end{aligned}
\end{equation}

The guided soft Bellman operator is monotone. Repeated application of this operator consequently yields
\begin{equation}
    \begin{aligned}
        Q_G^{\pi_{\mathrm{old}}}
        &\leq
        \mathcal{T}_G^{\pi_{\mathrm{new}}}
        Q_G^{\pi_{\mathrm{old}}}\\
        &\leq
        \left(\mathcal{T}_G^{\pi_{\mathrm{new}}}\right)^2
        Q_G^{\pi_{\mathrm{old}}}\\
        &\leq \cdots.
    \end{aligned}
\end{equation}

Since $\gamma\in(0,1)$, the guided soft Bellman operator is a contraction and repeated application converges to its unique fixed point, $Q_G^{\pi_{\mathrm{new}}}$. Hence,
\begin{equation}
    Q_G^{\pi_{\mathrm{old}}}(s,a)
    \leq
    Q_G^{\pi_{\mathrm{new}}}(s,a),
    \qquad
    \forall (s,a)\in\mathcal{S}\times\mathcal{A}.
\end{equation}

This completes the proof.
\hfill$\square$

\section{Proof of Theorem 1}
\label{AppendixTh2}

Let $\{\pi_n\}_{n=0}^{\infty}$ be the sequence of policies obtained by alternating between exact guided soft policy evaluation and policy improvement, with a fixed guide policy $\pi_G$. From Lemma 1, we have
\begin{equation}
    Q_G^{\pi_n}(s,a)
    \leq
    Q_G^{\pi_{n+1}}(s,a),
    \qquad
    \forall (s,a)\in\mathcal{S}\times\mathcal{A}.
\end{equation}

Since the reward function is bounded, the action space is finite, and the guide policy has full support, the guided soft action-value functions are bounded. Therefore, the sequence of action-value functions is monotonically increasing and bounded, and consequently converges to a limiting action-value function $Q_\infty$.

To establish the optimality of this limit, we define the guided soft Bellman optimality operator as
\begin{equation}
    \begin{aligned}
        \mathcal{T}_G^*Q(s,a)
        =
        r(s,a)+
        \gamma\mathbb{E}_{s'\sim P(\cdot\mid s,a)}
        \left[
            \max_{\pi'\in\Pi}
            \mathcal{F}_G(\pi',Q;s')
        \right].
    \end{aligned}
\end{equation}

The entropy and guidance terms are independent of $Q$. Thus, for any two action-value functions $Q_1$ and $Q_2$,
\begin{equation}
    \left\|
        \mathcal{T}_G^*Q_1-
        \mathcal{T}_G^*Q_2
    \right\|_\infty
    \leq
    \gamma\|Q_1-Q_2\|_\infty.
\end{equation}

Hence, $\mathcal{T}_G^*$ is a contraction and admits a unique fixed point, denoted by $Q_G^*$.

By the policy improvement step and Lemma 1,
\begin{equation}
    Q_G^{\pi_n}
    \leq
    \mathcal{T}_G^*Q_G^{\pi_n}
    \leq
    Q_G^{\pi_{n+1}}.
\end{equation}

Taking the limit as $n\rightarrow\infty$ and using the continuity of $\mathcal{T}_G^*$, we obtain
\begin{equation}
    Q_\infty
    =
    \mathcal{T}_G^*Q_\infty.
\end{equation}

Since the fixed point of $\mathcal{T}_G^*$ is unique, it follows that
\begin{equation}
    Q_\infty=Q_G^*.
\end{equation}

Furthermore, for $\alpha>0$, the policy improvement objective is strictly concave over the space of action distributions. Its unique optimizer is given by
\begin{equation}
    \pi_{n+1}(a\mid s)
    =
    \frac{
        \pi_G(a\mid s)^{\frac{\lambda}{\alpha+\lambda}}
        \exp\left(
            \frac{Q_G^{\pi_n}(s,a)}{\alpha+\lambda}
        \right)
    }{
        \displaystyle
        \sum_{a'\in\mathcal{A}}
        \pi_G(a'\mid s)^{\frac{\lambda}{\alpha+\lambda}}
        \exp\left(
            \frac{Q_G^{\pi_n}(s,a')}{\alpha+\lambda}
        \right)
    }.
\end{equation}

Since $Q_G^{\pi_n}$ converges to $Q_G^*$, the sequence of policies converges to the corresponding optimal guided soft policy $\pi_G^*$.

Finally, for any policy $\pi\in\Pi$, the optimality operator satisfies
\begin{equation}
    \mathcal{T}_G^\pi Q_G^*
    \leq
    \mathcal{T}_G^*Q_G^*
    =
    Q_G^*.
\end{equation}

Repeated application of $\mathcal{T}_G^\pi$ yields
\begin{equation}
    Q_G^\pi(s,a)
    \leq
    Q_G^{\pi_G^*}(s,a),
    \qquad
    \forall \pi\in\Pi,\,
    (s,a)\in\mathcal{S}\times\mathcal{A}.
\end{equation}

Therefore, guided soft policy iteration converges to an optimal policy with respect to the guided maximum entropy objective.

\hfill$\square$

\section{Proof of Theorem 2}
\label{Appendix1}

For a given state $s$ and a fixed action-value function $Q_\theta$, let
\begin{equation}
    p_Q(\cdot\mid s)
    =
    \frac{\exp(Q_\theta(s,\cdot)/\alpha)}
         {Z_\theta(s)}
\end{equation}
denote the Boltzmann distribution induced by the action-value function.

For simplicity, we define
\begin{equation}
    \mathcal{L}(\pi)
    =
    \alpha D_{\mathrm{KL}}\left(
        \pi(\cdot\mid s)\|p_Q(\cdot\mid s)
    \right)
\end{equation}
and
\begin{equation}
    \mathcal{R}_G(\pi)
    =
    D_{\mathrm{KL}}\left(
        \pi(\cdot\mid s)\|\pi_G(\cdot\mid s)
    \right).
\end{equation}

The optimizers of the SAC and GSAC policy objectives can then be expressed as
\begin{equation}
    \pi_{\mathrm{SAC}}
    =
    \arg\min_{\pi\in\Pi}\mathcal{L}(\pi)
\end{equation}
and
\begin{equation}
    \pi_{\mathrm{GSAC}}
    =
    \arg\min_{\pi\in\Pi}
    \left[
        \mathcal{L}(\pi)+
        \lambda\mathcal{R}_G(\pi)
    \right].
\end{equation}

By the optimality of $\pi_{\mathrm{SAC}}$, we have
\begin{equation}
    \mathcal{L}(\pi_{\mathrm{SAC}})
    \leq
    \mathcal{L}(\pi_{\mathrm{GSAC}}).
\end{equation}

Similarly, by the optimality of $\pi_{\mathrm{GSAC}}$,
\begin{equation}
    \begin{aligned}
        \mathcal{L}(\pi_{\mathrm{GSAC}})
        +\lambda\mathcal{R}_G(\pi_{\mathrm{GSAC}})
        \leq
        \mathcal{L}(\pi_{\mathrm{SAC}})
        +\lambda\mathcal{R}_G(\pi_{\mathrm{SAC}}).
    \end{aligned}
\end{equation}

Combining these two inequalities yields
\begin{equation}
    \begin{aligned}
        \lambda\left[
            \mathcal{R}_G(\pi_{\mathrm{GSAC}})
            -\mathcal{R}_G(\pi_{\mathrm{SAC}})
        \right]
        &\leq
        \mathcal{L}(\pi_{\mathrm{SAC}})
        -\mathcal{L}(\pi_{\mathrm{GSAC}})\\
        &\leq 0.
    \end{aligned}
\end{equation}

Since $\lambda>0$, it follows that
\begin{equation}
    D_{\mathrm{KL}}\left(
        \pi_{\mathrm{GSAC}}(\cdot\mid s)
        \|\pi_G(\cdot\mid s)
    \right)
    \leq
    D_{\mathrm{KL}}\left(
        \pi_{\mathrm{SAC}}(\cdot\mid s)
        \|\pi_G(\cdot\mid s)
    \right).
\end{equation}

In particular, if the guide policy is an optimal policy $\pi_G=\pi^*$, we obtain
\begin{equation}
    D_{\mathrm{KL}}\left(
        \pi_{\mathrm{GSAC}}(\cdot\mid s)
        \|\pi^*(\cdot\mid s)
    \right)
    \leq
    D_{\mathrm{KL}}\left(
        \pi_{\mathrm{SAC}}(\cdot\mid s)
        \|\pi^*(\cdot\mid s)
    \right).
\end{equation}

Therefore, given the same action-value function, incorporating guidance from an optimal policy produces a policy that is at least as close to the optimal policy in terms of KL-divergence as the policy obtained using the standard SAC objective.

\hfill$\square$
\end{document}